\documentclass[journal]{IEEEtran}

\usepackage{amsmath,amssymb,amsfonts}
\usepackage{bm}
\usepackage{dsfont}
\usepackage{textcomp}

\usepackage{graphicx}
\usepackage{tabularx}
\usepackage{booktabs}
\usepackage{bigstrut}
\usepackage{multirow}

\usepackage{algorithm}
\usepackage{algpseudocode}

\usepackage{xcolor}
\usepackage{cite}
\usepackage{comment}
\usepackage[normalem]{ulem}
\usepackage{fix-cm}
\usepackage{anyfontsize}
\usepackage{enumitem}

\usepackage[
colorlinks=true,
linkcolor=blue,
citecolor=blue,
urlcolor=blue
]{hyperref}

\newtheorem{lem}{Lemma}[section]
\newtheorem{theo}{Theorem}[section]

\newtheorem{prop}{Proposition}[section]
\newtheorem{rem}{Remark}

\newtheorem{ex}{Example}

\newtheorem{ass}{Assumptions}

\DeclareMathOperator*{\argmin}{arg\,min}

\providecommand{\proof}{\paragraph*{Proof}}
\newcommand{\carre}{\hfill$\Box$}

\graphicspath{{./}{../}}

\begin{document}
	
	
	\title{Online Optimization for Randomized Network
		Resource Allocation with Long-Term Constraints}
	
	\author{
		Ahmed Sid-Ali,
		Amirhossein Asgharnia,
		Ioannis Lambadaris,
		Yiqiang Q. Zhao,
		and Gennady Shaikhet%
		\thanks{Ahmed Sid-Ali, Yiqiang Q. Zhao, and
			Gennady Shaikhet are with the School of
			Mathematics and Statistics, Carleton University,
			Ottawa, Canada
			(e-mail: Ahmed.Sidali@carleton.ca).}%
		\thanks{Amirhossein Asgharnia and Ioannis Lambadaris
			are with the Department of Systems and
			Computer Engineering, Carleton University,
			Ottawa, Canada
			(e-mail: amirhosseinasgharnia@cmail.carleton.ca).}%
		\thanks{This work was supported by a grant from
			the Natural Sciences and Engineering Research
			Council of Canada and Ericsson Canada.}%
		\thanks{Corresponding author: Ahmed Sid-Ali
			(e-mail: Ahmed.Sidali@carleton.ca).}%
	}
	
	\markboth
	{Sid-Ali et al.: Online Optimization for Randomized Network Resource Allocation}
	{Sid-Ali et al.: Online Optimization for Randomized Network Resource Allocation}
		\maketitle
	
	\begin{abstract}
		This paper investigates online resource reservation in communication networks with discrete reservation decisions and unknown job requests. The objective is to minimize reservation costs while satisfying a long-term constraint on the combined job transfer and violation costs. We propose a randomized Online Lagrange Multipliers (OLM) algorithm that optimizes a probability distribution over feasible reservation actions and accommodates job transfers between servers. We establish finite-horizon high-probability bounds on cumulative constraint violation and static regret relative to a $K$-benchmark, defined as the best fixed decision in hindsight satisfying the average constraint over every sliding window of length $K$. Under suitable choices of the benchmark window and step sizes, these bounds yield sublinear regret and constraint violation for OLM. To address the exponential growth of the reservation space, we introduce a Fuzzy Online Lagrange Multipliers (FOLM) algorithm based on a Takagi-Sugeno fuzzy inference system, which reduces the dimension of the online optimization problem and the storage requirements of the cost representation. Numerical experiments under correlated, uncorrelated, and adaptive adversarial requests compare OLM and FOLM with existing constrained online optimization methods, including drift-plus-penalty and COLD. Under random demand, OLM and FOLM achieve average constraint costs close to the prescribed threshold, with FOLM requiring substantially fewer decision variables at the expense of moderately higher reservation costs. The results further highlight the influence of the benchmark window on finite-horizon performance, the difficulties posed by adaptive adversarial requests, and the conservativeness of the theoretical bounds.
	\end{abstract}
	
	
	


\section{Introduction}

Online Convex Optimization (OCO) is a mathematical framework for sequential decision-making in dynamic and uncertain environments. In this setting, a decision maker selects an action from a convex feasible set at each time step, before observing the corresponding cost function, to minimize cumulative cost over time. In constrained OCO, the decision maker must additionally satisfy constraints, which may be imposed on the cumulative values of other cost functions over the time horizon. Unlike offline optimization, where the entire sequence of cost functions is known in advance, online decisions must be made sequentially using only the information available from past observations.

An important feature of the OCO framework is that it does not necessarily require statistical assumptions on the data-generating process. In particular, performance guarantees can be established for arbitrary sequences of cost and constraint functions, without requiring
knowledge of their underlying probability distributions. This makes OCO particularly suitable for resource allocation in communication networks, where traffic demands and operating conditions may vary unpredictably over time. OCO has been extensively studied and applied in a variety of domains, including control theory, game theory, economics, signal processing, and communication networks; see, e.g.,
\cite{bertsekas1997,hazan2016,shalev2012,cesa2021} and the references therein.

Since future cost functions are unknown when decisions are made, an online algorithm cannot generally achieve the optimal cumulative cost attainable with complete knowledge of the entire data sequence. Its performance is therefore commonly evaluated relative to a benchmark
selected in hindsight, such as the best fixed decision over the time horizon. The difference between the cumulative cost incurred by the online algorithm and that of the benchmark is referred to as \emph{regret}, a central performance measure in online optimization;
see, e.g., \cite{Zink2003,hazan2016,liakopoulos-phd}.

An important application of online optimization arises in \emph{resource reservation} problems, where decisions must be made in advance to provision resources for uncertain future demands; see, e.g.,
\cite{chen2017,cao2018,Koppel2015,Pas2019,liakopoulos2019}. In this paper, we consider a communication network consisting of $N$ interconnected servers, where the network operator must reserve resources at each server before the corresponding job requests are revealed. Once the requests are observed, jobs may be transferred between servers to improve resource utilization and accommodate fluctuations in demand. However, such transfers incur additional costs,
while requests that cannot be satisfied result in violation penalties. The objective is to minimize the cumulative reservation cost while ensuring that the time-average combined transfer and violation costs remain below a prescribed threshold. To address this problem, we develop a randomized Online Lagrange Multipliers (OLM) approach for resource reservation with long-term constraints. The key idea is to embed the discrete reservation problem into the convex space of probability distributions over feasible reservation actions. Since the expected cost functions are linear in these distributions, this reformulation enables the application of a primal-dual algorithm combining a proximal update of the reservation distribution with a projected gradient ascent update of the Lagrange multiplier. At each time slot, a feasible reservation action is sampled from the resulting distribution. The algorithm updates its decisions using previously observed job requests, without requiring a statistical model of the demand process.

In constrained online optimization, the choice of the hindsight benchmark plays a crucial role in establishing meaningful regret guarantees. In particular, the benchmark may be required to satisfy the constraints at every time slot or only on average over the entire time horizon. An intermediate approach is to impose the constraints
on average over every sliding window of length $K$, where $1\leq K\leq T$. This leads to the notion of \emph{regret against a $K$-benchmark}, introduced in \cite{liakopoulos2019}, which compares the online algorithm with the best fixed decision in hindsight satisfying
these window-based constraints. In our setting, reservation decisions are randomized, so both the incurred costs and the regret are random
variables. We therefore establish finite-horizon high-probability bounds on regret relative to the $K$-benchmark, together with bounds on cumulative constraint violation. Under appropriate choices of
$K$ and the algorithm step sizes, these bounds are sublinear in the time horizon $T$. In contrast, when $K=T$, sublinear regret and constraint violation cannot generally be guaranteed simultaneously, as
illustrated by the counterexample in Appendix~\ref{imposs-hind-sec}, consistent with the impossibility results of \cite{mannor2009}.

Despite its theoretical guarantees, the OLM approach faces significant scalability challenges. In particular, the number of feasible joint reservation actions grows exponentially with the number of servers, leading to a high-dimensional probability distribution. Moreover,
evaluating and storing the constraint costs associated with reservation-request pairs becomes computationally demanding as the network size increases. To address these limitations, we introduce a Fuzzy Online Lagrange Multipliers (FOLM) approach based on a Takagi--Sugeno fuzzy inference system~\cite{takagi1985}. The proposed method approximates the reservation and constraint cost functions using fuzzy rules and replaces the probability distribution over individual reservation actions with a lower-dimensional distribution over these rules. This reduced-order formulation aims to improve computational efficiency while preserving the ability to generate feasible reservation decisions. We evaluate its performance numerically against OLM under different request scenarios.

The numerical experiments provide further insights into the practical behavior of the proposed algorithms. Under correlated and uncorrelated requests, OLM achieves average constraint costs close to the prescribed threshold, while FOLM exhibits comparable
constraint satisfaction with a substantially smaller cost representation. The results also highlight the influence of the benchmark window and step-size selection on finite-horizon performance, the challenges posed by adaptive adversarial requests, and the conservativeness of the theoretical bounds.

The remainder of this paper is organized as follows. Section~\ref{sec:model-sec} introduces the network resource reservation problem, and Section~\ref{rand-formulation-sec} presents its randomized formulation. Section~\ref{sec:lagrange} develops the OLM algorithm and establishes its theoretical performance guarantees. Section~\ref{sec:fuzzy_lagrange} introduces the FOLM
approach, while Section~\ref{sec:results} presents the numerical experiments and performance comparisons. Finally, Section~\ref{sec:conclusion} concludes the paper. The appendices contain the mathematical proofs and details of the fuzzy inference system and its training procedure.

\section{Online Resource Reservation in Communication Networks}  
\label{sec:model-sec}

Consider a communication network consisting of $N$ interconnected servers that provide computing resources to clients. We assume that a single type of resource (e.g., CPU or memory) is available at each server. Time is divided into discrete slots indexed by $t\in\mathbb{N}^*$. At the beginning of each time slot $t$, the network administrator must reserve resources at each server before observing the corresponding job requests.

Specifically, each server $n\in\{1,\ldots,N\}$ can
reserve up to $m_n\in\mathbb{N}^*$ resource units.
The set of feasible reservation levels at server $n$
is defined as $\mathcal{A}_n=\{1,\ldots,m_n\}$, $n=1,\ldots,N$. The overall reservation space is given by the Cartesian product $\mathcal{A}=\prod_{n=1}^{N}\mathcal{A}_n$, with cardinality $|\mathcal{A}|=\prod_{n=1}^{N}m_n$.
At each time slot $t$, the following sequence of events occurs:
\begin{itemize}
    \item \textbf{Resource Reservation:}
    The network administrator selects a reservation vector $a^t=[a_1^t,\ldots,a_N^t]^\top\in\mathcal A$, where $a_n^t$ denotes the number of resource units reserved at server $n$.

    \item \textbf{Job Requests:}
    After the reservation decision is made, clients reveal their job requests $b^t=[b_1^t,\ldots,b_N^t]^\top\in\mathcal B$, where $b_n^t$ denotes the resource demand at server $n$. Throughout this paper, we assume that $\mathcal B=\mathcal A$.

    \item \textbf{Job Transfer:}
    After observing the requests, the administrator may redistribute jobs between servers to compensate for imbalances between reserved resources and actual demand. Let $\delta_{n,m}^t\in\mathbb N_0$ denote the number of jobs transferred from server $n$ to server $m$
    during time slot $t$, for $n,m\in\{1,\ldots,N\}$ with $n\neq m$.
\end{itemize}

We associate reservation, transfer, and violation costs
with the decisions made at each time slot, as follows. The cost of reserving resources is defined by $C_R(a^t)
    =\sum_{n=1}^{N}f_n^R(a_n^t)$, where $f_n^R$ is a nonnegative reservation cost function for server $n$. The cost of transferring jobs between servers is given by $C_T(a^t,b^t)
    =\sum_{n=1}^{N}\sum_{m\neq n}
    f_{n,m}^T(\delta_{n,m}^t)$, where $f_{n,m}^T$ is a nonnegative cost function associated with transfers from server $n$ to server $m$. When the reserved resources, including possible job transfers, are insufficient to satisfy all requests, a violation cost is incurred. It is defined by 
    \begin{align}
    C_V(a^t,b^t)
    =\sum_{n=1}^{N}
    f_n^V\big(
        (b_n^t-a_n^t)^+
        -\sum_{m\neq n}\delta_{n,m}^t
    \big),
    \end{align}
    where $f_n^V$ is a nonnegative cost function associated with unsatisfied requests at server $n$. At each time slot \( t \), after receiving the job requests \( b^t \), the job transfer variables \(\{ \delta^t_{n,m}:1\leq n,m\leq N, n\neq m\} \) are selected to minimize the combined transfer and violation costs. This is formulated as the following optimization problem:

\begin{equation}
\begin{split}
   \min\limits_{\substack{\delta_{n,m}^t\in\mathbb{N}:\\1\leq n,m\leq N}}& \sum\limits_{n=1}^N\big(\sum\limits_{m\neq n}f^T_n(\delta^t_{n,m})+f^V_n\big(b_n^t-a_n^t-\sum\limits_{m\neq n}\delta^t_{n,m}\big)\big)\\
    \text{subject to:}\\
& \sum_{m\neq n}\delta_{n,m}^t
\leq (b_n^t-a_n^t)^+,
\quad n=1,\ldots,N,
\nonumber\\
& \sum_{n\neq m}\delta_{n,m}^t
\leq (a_m^t-b_m^t)^+,
\quad m=1,\ldots,N,
\nonumber\\
& \delta_{n,m}^t\in\mathbb{N}_0,
\quad n\neq m.
    		\label{delta-opt-prob}
\end{split}
\end{equation}

Note that the job transfer coefficients $\delta^t_{n,m}$, for $1\leq n,m\leq N$, depending on both \( a^t \) and \( b^t \) at each time slot $t$. However, this dependency is suppressed here to maintain concise notation.

\begin{figure}[t]
\center
\includegraphics[scale=1]{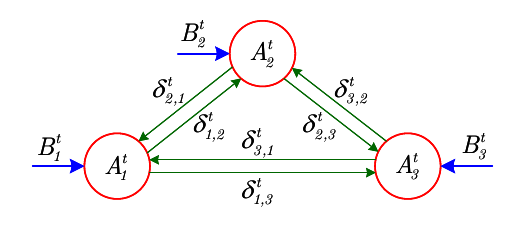}
\caption{The network model for three nodes at time $t$}
\label{fig:model}       
\end{figure}

The network administrator aims to minimize the cumulative reservation cost while keeping the time-average combined transfer and violation costs below a prescribed threshold $v>0$. To this end, we define the constraint cost as $C_C(a^t,b^t)=C_V(a^t,b^t)+C_T(a^t,b^t)$.
The corresponding optimization problem over a finite time horizon $T$ is formulated as
\begin{equation}
\begin{aligned}
\min_{a^1,\ldots,a^T\in\mathcal A}\quad
& \sum_{t=1}^{T} C_R(a^t)\\
\text{subject to}\quad
& \frac{1}{T}\sum_{t=1}^{T}
C_C(a^t,b^t)\leq v.
\end{aligned}
\label{opt-pb-no-rand}
\end{equation}
Given that the reservation decision $a^t$ must be made before observing the corresponding request $b^t$, the complete request sequence is not available when decisions are made. Our objective is therefore to design an online algorithm that generates reservation decisions sequentially and performs competitively against an appropriate hindsight benchmark. We assess its performance through two criteria: regret and cumulative constraint violation. We first consider regret relative to a fixed hindsight benchmark. Following the notion of \emph{regret against a $K$-benchmark}, introduced in \cite{mannor2009,liakopoulos2019}, we consider a fixed time horizon $T>0$ and an integer $1\leq K\leq T$. The benchmark $a_K^\star$ corresponds to the best fixed reservation decision, selected with complete knowledge of the request sequence, that satisfies the constraint on average over every sliding window of length $K$. Specifically, $a_K^\star$ is defined as the optimal solution of the following constrained optimization problem:
\begin{equation}
    \begin{split}
        \left\{
        \begin{tabular}{l}
            $\min\limits_{a\in\mathcal{A}} C_R(a)$,\\
            \text{subject to:}\\
            $\quad\frac{1}{K}\sum\limits_{k=t}^{t+K-1}C_C(a,b^{k})\leq v,$
            $\forall t=1,\ldots,T-K+1$,
        \end{tabular}
        \right.
    \end{split}
    \label{opt-pb-hind-no-rand}
\end{equation}
where the sequence of job requests $\{b^t\}_{t=1}^T$ is assumed to be known in advance. Since the benchmark is a fixed reservation decision over the entire horizon, its reservation cost remains constant across time slots. Consequently, the objective function in \eqref{opt-pb-hind-no-rand} does not require a summation over time. Given a sequence $\{a^t\}_{t=1}^T$ of reservations generated by the online algorithm, the regret relative to $a_K^\star$ is defined as
\begin{align}
    R^{K}_T= \sum_{t=1}^T \big( C_R(a^t)- C_R(a_K^*)\big).
    \label{reg-non-rand}
\end{align}

The notion of regret against a $K$-benchmark provides flexibility in specifying the constraints imposed on the hindsight comparator. When $K=1$, the benchmark $a_K^\star$ must satisfy $C_C(a_K^\star,b^t)\leq v$ at every time slot $t=1,\ldots,T$. This stringent requirement may lead to a relatively high reservation cost for the benchmark, allowing the online algorithm to achieve negative regret, possibly at the expense of constraint violations. In contrast, when $K=T$, the benchmark is only required to satisfy the constraint on average over the entire time horizon, allowing greater flexibility in the choice of its reservation vector. In Appendix~\ref{imposs-hind-sec}, we provide a counterexample showing that, for $K=T$, sublinear regret cannot generally be guaranteed simultaneously with sublinear cumulative constraint violation. The choice of $K$ therefore influences both the benchmark's feasibility requirements and the achievable regret guarantees. Our objective is to develop online algorithms with sublinear upper bounds on regret and cumulative constraint violation under suitable conditions.

In addition to regret, a second important performance metric is the cumulative constraint violation. Since reservation decisions must be made before observing the corresponding job requests, the constraint
$C_C(a^t,b^t)\leq v$ cannot generally be guaranteed at every time slot. Instead, the objective is to control constraint satisfaction over the entire time horizon. To quantify this, we define
\begin{align}
\Upsilon_T = \sum_{t=1}^T \big( C_C(a^t, b^t) - v \big),
\label{cumul-constr}
\end{align}
which measures the cumulative deviation of the constraint cost from the prescribed threshold $v$. In particular, a sublinear upper bound on $\Upsilon_T$ ensures that the time-average constraint cost asymptotically does not exceed $v$. Our objective is therefore to establish sublinear upper bounds on both the regret $R_T^K$ and
the cumulative constraint violation $\Upsilon_T$.

\begin{rem}
An alternative approach is to minimize the combined reservation, transfer, and violation costs without imposing a separate long-term constraint. This leads to an unconstrained online optimization problem, as studied in \cite{Sidali+al24}.
\end{rem}

\section{Online Randomized Reservations}  
\label{rand-formulation-sec}

Classical gradient-based online convex optimization methods typically require a convex decision space; see, e.g., \cite{neely2017online} and the references therein. In our setting, however, the reservation space $\mathcal{A}=\prod_{n=1}^N\mathcal{A}_n$ is finite and discrete, preventing the direct application of these methods. To address this
difficulty, we introduce randomized reservation decisions by considering probability distributions over $\mathcal{A}$. This allows us to reformulate the problem over the convex probability simplex.

Specifically, at each time slot $t\in\mathbb{N}^*$, the online algorithm selects a probability distribution $P^t$ from the space
\begin{align}
    \mathcal{P}(\mathcal{A})=\bigg\{P=(p_a)_{a\in\mathcal{A}}\in\mathbb{R}^{|\mathcal{A}|}_{+}:\mbox{ $\sum\limits_{a\in\mathcal{A}}p_{a}=1$}\bigg\},
    \label{eq:pdf_definition}
\end{align}
of probability distributions over the reservation set $\mathcal{A}$, where $|\mathcal{A}|=\prod_{n=1}^N m_n$. A reservation vector $a^t$ is then sampled according to $P^t$. The distribution $P^t$ is updated sequentially using information available from previous time slots, as detailed in Section~\ref{sec:lagrange}.

\section{Online Lagrange Multipliers (OLM) approach}  
\label{sec:lagrange}
 The Lagrange multiplier method is widely used in classical convex optimization literature. The main idea relies on the Karush-Kuhn-Tucker theorem, which states that finding an optimal point for a constrained optimization problem is akin to finding a saddle point of the corresponding Lagrangian function (\textit{cf} \cite[Section I.5]{boyd2004}). Popular saddle-point methods are the Arrow-Hurwicz-Uzawa algorithms, which alternate between minimizing the Lagrangian function with respect to the primal variable and performing a gradient ascent for the dual variable, given the primal variable; see, e.g., \cite{zhang2011,he2022}. Online versions of these methods have been recently proposed (see, e.g., \cite{chen2017,zhang2023}). Following the same spirit, we propose an online saddle-point algorithm that aims to achieve sublinearity in terms of the regret $R_T^K$ defined in $(\ref{reg-non-rand})$ and total average violations overall $K$-slots $\Upsilon_T$ defined in $(\ref{cumul-constr})$.

To motivate the proposed algorithm, consider first the following idealized per-slot constrained optimization problem, defined for each time slot
$t=1,2,\ldots$:
\begin{equation}
\begin{split}
\left\{
\begin{tabular}{l}
$\min\limits_{P^t\in\mathcal{P}(\mathcal{A})} \mathbb{E}_{P^t}[C_R(a)]$,\\
subject to: $\mathbb{E}_{P^t}[C_C(a,b^t)]-v\leq 0$.
\end{tabular}
\right.
\end{split}
\end{equation}
This formulation imposes an instantaneous constraint and serves as a starting point for constructing the online primal-dual updates. In particular, it is not equivalent to the original long-term constrained problem. We associate with each time slot the Lagrangian function
\begin{equation}
\begin{split}
\mathcal{L}^t&(P^t,\lambda_t)=\mathbb{E}_{P^t}[C_R(a)]+\lambda_t \big(\mathbb{E}_{P^t}[C_C(a,b^{t})\big]-v \big),
\end{split}
\label{eq:lagrangian_eq}
\end{equation}
where $\lambda_t\geq 0$ denotes the Lagrange multiplier at time slot $t$. Since the distribution $P^t$ must be selected before observing the request $b^t$, the instantaneous Lagrangian cannot be evaluated
at the time of the reservation decision. We therefore use the request observed at the previous time slot to construct the following
surrogate Lagrangian:
\begin{equation}
\begin{split}
\tilde{\mathcal{L}}^t&(P^t,\lambda_t)= \mathbb{E}_{P^t}[C_R(a)]+\lambda_t \big(\mathbb{E}_{P^t}[C_C(a,b^{t-1})\big]-v \big).
\end{split}
\label{lag-new}
\end{equation}
This delayed-information formulation is used in both the primal and dual updates of OLM.

To stabilize the primal updates, we introduce a quadratic proximal term that penalizes deviations from the distribution selected at the previous time slot. Accordingly, at each time step $t$, the reservation distribution $P^t$ is obtained by solving
\begin{equation}
\begin{split}
\min_{P\in\mathcal{P}(\mathcal{A})}\bigg(\tilde{\mathcal{L}}^t(P,\lambda_t)+\frac{1}{2\alpha} \big\|P-P^{t-1}\big\|^2\bigg),
\label{appro-lag-quad}
\end{split}
\end{equation}
where $\|\cdot\|$ denotes the Euclidean norm and $\alpha>0$ is the primal step size. The parameter $\alpha$ controls the trade-off between minimizing the surrogate Lagrangian and remaining close to the previous reservation distribution. In particular, smaller values
of $\alpha$ impose a stronger penalty on changes between consecutive distributions. Notice that quadratic proximal terms are widely used in online optimization; see, e.g., \cite{chen2017,neely2017online,cao2018}. In our setting, the proximal term helps limit abrupt changes in the reservation distribution and makes the primal objective strongly convex over the probability simplex. This property is useful for establishing the theoretical performance guarantees presented in Appendix~\ref{tec-result}. Related regularization techniques also appear in classical optimization, particularly in proximal point methods \cite{rockafellar1976,parikh2014}.

 The Lagrange multiplier is updated through a projected gradient-ascent step, using the constraint cost associated with the previously observed request. Specifically, the sequence $\{\lambda_t\}_{t\geq 1}$ is updated as follows:
 \begin{equation}
     \begin{split}
     &\lambda_{t+1}=\bigg[\lambda_t+\mu\big( \mathbb{E}_{P^t}[C_C(a,b^{t-1})\big]-v\big)\bigg]^+
 \label{lamb-func-new}
     \end{split}
 \end{equation}
where $\mu>0$ is the dual step size, and $(x)^+=\max\{0,x\}$ for any $x\in\mathbb{R}$. Both the primal and dual updates use the request
observed at the previous time slot. In particular, the use of $b^{t-1}$ in the multiplier update is intentional and is consistent with the delayed information structure underlying our theoretical analysis. We summarize our approach in Algorithm \ref{al:algorithm_1}.

\begin{algorithm}[t]
    \begin{algorithmic}[1]
        \State Set parameters:
        \Statex $\alpha>0$ (primal step size)
        \Statex $v>0$ (constraint threshold)
        \Statex $\mu>0$ (dual step size)
        \State Initialize $\lambda_1=\lambda_2=0$.
        \State Initialize the probability distribution uniformly:
        \Statex $P^0=P^1=
        [\frac{1}{|\mathcal{A}|},\ldots,
        \frac{1}{|\mathcal{A}|}]^\top$.
        \State Sample $a^1$ according to $P^1$.
        \State Observe $b^1$ and incur the costs.
        \For{$t=2,\ldots,T$}
            \State Solve the following optimization:
            \Statex
            $P^t=\argmin\limits_{P\in\mathcal{P}(\mathcal{A})}
            \big(
            \tilde{\mathcal{L}}^t(P,\lambda_t)
            +\frac{1}{2\alpha}\|P-P^{t-1}\|^2\big)$
            \State Update the Lagrange multiplier:
            \Statex
            $\lambda_{t+1}=
            \big[
            \lambda_t+\mu\big(
            \mathbb{E}_{P^t}[C_C(a,b^{t-1})]-v
            \big)
            \big]^+$
            \State Sample $a^t$ according to $P^t$.
            \State Observe $b^t$ and incur the costs.
        \EndFor
    \end{algorithmic}
    \caption{Online Lagrange Multipliers (OLM) Approach}
    \label{al:algorithm_1}
\end{algorithm}

\subsection{Performance analysis}
\label{per-sec}

We now analyze the performance of Algorithm \ref{al:algorithm_1} over a finite time horizon $T\in\mathbb{N}^*$. We first establish an upper
bound on the cumulative constraint violation, followed by an upper bound on the regret. Before stating the main results, we introduce the following assumptions.

\begin{ass}
\begin{enumerate}
\item There exists a constant $\Theta>0$ such that,
for all $a,b\in\mathcal{A}$,
\begin{align*}
\big|C_R(a)\big|\leq \Theta,\big|C_T(a,b)\big|\leq \Theta,\mbox{ and } \big|C_V(a,b)\big|\leq \Theta.
\end{align*}

\item There exists a nonempty subset $\mathcal{E}\subset\mathcal{P}(\mathcal{A})$ such that, for all $P\in\mathcal{E}$,
\begin{align*}
\mathbb{E}_P[C_C(a,b)]-v\leq 0, \mbox{ for all $b\in\mathcal{A}$}.
\end{align*}

\item There exists a probability distribution $\tilde{P}\in\mathcal{E}$, called a \textit{Slater distribution}, and a constant $\eta>0$ such that
\begin{align*}
\mathbb{E}_{\tilde{P}}[C_C(a,b)]-v\leq -\eta, \mbox{ for all $b\in\mathcal{A}$}.
\end{align*}
\end{enumerate}
\label{ass-1}
\end{ass}

\begin{rem}
The set $\mathcal{E}$ consists of probability distributions satisfying the constraint for every possible request vector $b\in\mathcal{A}$. The existence of the Slater distribution $\tilde{P}$ ensures uniform strict feasibility of the expected constraint, a property that will be used to control the Lagrange multipliers in the subsequent analysis.
\end{rem}

\subsubsection{Violation constraint bound}

We first establish an upper bound on the cumulative constraint violation defined in \eqref{cumul-constr}. The proof is given in Appendix~\ref{coro-const-lag-proof}.

\begin{theo}
Suppose Assumptions~\ref{ass-1} hold and let $\lambda_1=\lambda_2=0$. Then, for any $T\geq 2$ and $0<\delta<1$, the cumulative constraint violation defined in \eqref{cumul-constr} satisfies
\begin{align}
\mathbb{P}\bigg(
\frac{1}{T}\Upsilon_T
\leq
\frac{1}{T}\Omega_T(\alpha,\mu)
+\sqrt{\frac{1}{2T}
\log(\delta^{-1})\,4\Theta^2}
\bigg)
\geq 1-\delta,
\label{bound-ups-lag}
\end{align}
where
\begin{align*}
\Omega_T(\alpha,\mu)
&=\frac{\theta_{T+1}}{\mu}
+2\alpha\Theta^2|\mathcal{A}|(T-1)\\
&\quad+4\Theta^2|\mathcal{A}|
\sqrt{2\alpha\mu}(T-1)\\
&\quad+4\alpha\Theta^2|\mathcal{A}|
\sqrt{
2B\mu^2+
\frac{\alpha|\mathcal{A}|\Theta^2\mu}{4}
+2\mu\Theta
}\,T^{3/2}\\
&\quad+2\Theta-v,
\end{align*}
and, for all $t=1,2,\ldots$,
\begin{equation}
\begin{split}
\theta_t
&=\sqrt{
\bigg(
2B\mu^2+
\frac{\alpha|\mathcal{A}|\Theta^2\mu}{4}
+2\mu\Theta
\bigg)t+\frac{2\mu}{\alpha}
}.
\end{split}
\label{theta-def}
\end{equation}
Here, $B=\frac12(4\Theta^2+v^2)$, $\alpha,\mu>0$ are the step sizes,
$\Theta$ is defined in Assumption~\ref{ass-1}, and $v>0$ is the long-term constraint threshold.
\label{coro-const-lag}
\end{theo}

\subsubsection{Regret against the $K$-benchmark}

The next result establishes a high-probability upper bound on the regret associated with the sequence $\{a^t\}_{t=1}^T$ of randomized reservations generated by Algorithm~\ref{al:algorithm_1}. The proof is given in Appendix~\ref{coro-lag-reg-proof}.

\begin{theo}
Suppose that the conditions of Proposition~\ref{Theo-regret-K} hold. Then, for any $T\geq 2$, $1\leq K\leq T$, and $0<\delta<1$, the regret $R_T^K$
associated with Algorithm~\ref{al:algorithm_1} satisfies
\begin{equation}
\begin{split}
\mathbb{P}\bigg(
\frac{R_T^K}{T}
&\leq
\frac{\Psi_T(\alpha,\mu,K)}{T}
+\sqrt{\frac{2\Theta^2\log(\delta^{-1})}{T}}
\bigg)
\geq 1-\delta,
\end{split}
\label{reg-non-rand-bound}
\end{equation}
where
\begin{align*}
\Psi_T(\alpha,\mu,K)
&=\mu B\frac{(K-1)(2K-1)}{6}
+\frac{1}{\alpha}\\
&\quad+(T-K)
\left(
\mu BK+
\frac{\alpha|\mathcal{A}|\Theta^2}{8}
\right)
+\Theta K.
\end{align*}
Here, $B=\frac12(4\Theta^2+v^2)$, $\alpha,\mu>0$ are the step sizes, and $\Theta$ is the uniform cost bound in Assumption~\ref{ass-1}.
\label{coro-reg-lag}
\end{theo}

\begin{rem}
\label{rem:params}
Although the bounds in Theorems~\ref{coro-const-lag} and~\ref{coro-reg-lag} do not necessarily yield sublinear cumulative upper bounds for fixed step sizes, suitable horizon-dependent choices of $\alpha$ and $\mu$ ensure that both the normalized cumulative constraint violation and regret admit vanishing
upper bounds with high probability. To see this, let $K=\lfloor T^\varepsilon\rfloor,\mu=T^\gamma, \alpha=T^\beta$, where $0<\varepsilon<1,
-1<\gamma<-\varepsilon,-1<\beta<-\frac{1+\gamma}{2}$. First, from Theorem~\ref{coro-reg-lag}, the normalized deterministic regret bound satisfies
\begin{align*}
\frac{\Psi_T(\alpha,\mu,K)}{T}
=O\big(
&T^{\gamma+2\varepsilon-1}
+T^{-1-\beta}\\
&+T^{\gamma+\varepsilon}
+T^\beta
+T^{\varepsilon-1}
\big).
\end{align*}
All the exponents are strictly negative under the stated conditions. Hence,
\[
\frac{\Psi_T(\alpha,\mu,K)}{T}
\longrightarrow 0
\qquad\text{as }T\to\infty.
\]
Similarly, using the expression for $\Omega_T(\alpha,\mu)$ in
Theorem~\ref{coro-const-lag}, we obtain
\begin{align*}
\frac{\Omega_T(\alpha,\mu)}{T}
=O\big(
&T^{-(1+\gamma)/2}
+T^\beta\\
&+T^{(\beta+\gamma)/2}
+T^{\beta+(1+\gamma)/2}
\big).
\end{align*}
Again, all the exponents are strictly negative, and therefore
\[
\frac{\Omega_T(\alpha,\mu)}{T}
\longrightarrow 0
\qquad\text{as }T\to\infty.
\]
Consequently, for every fixed $0<\delta<1$, the high-probability
bounds
\begin{align*}
\mathbb{P}\bigg(
\frac{\Upsilon_T}{T}
&\leq
\frac{\Omega_T(\alpha,\mu)}{T}
+\Theta\sqrt{
\frac{2\log(\delta^{-1})}{T}
}
\bigg)\geq1-\delta
\end{align*}
and
\begin{align*}
\mathbb{P}\bigg(
\frac{R_T^K}{T}
&\leq
\frac{\Psi_T(\alpha,\mu,K)}{T}
+\Theta\sqrt{
\frac{2\log(\delta^{-1})}{T}
}
\bigg)\geq1-\delta
\end{align*}
have right-hand sides converging to zero as $T\to\infty$. The parameter choices above are sufficient but not necessary for obtaining sublinear upper bounds; other choices may also yield sublinear behavior. Furthermore, the bounds in Theorems~\ref{coro-const-lag} and~\ref{coro-reg-lag} are worst-case
guarantees with constants independent of the particular fixed sequence of
job requests. In practice, tighter performance may be observed, and the regret may even be negative. Indeed, the benchmark is restricted to a fixed allocation over the entire horizon, whereas the online algorithm can adapt its randomized reservations over time and may therefore achieve a lower cumulative reservation cost.
\end{rem}

\section{Fuzzy Online Lagrange Multipliers (FOLM) Approach}
\label{sec:fuzzy_lagrange}

The OLM approach introduced in Section~\ref{sec:lagrange} provides sublinear
upper bounds on the regret and cumulative constraint violation with high probability, under suitable choices of the algorithm parameters. Nevertheless, its scalability is limited as the number of nodes and the sizes of the reservation sets increase. Indeed, as discussed in Section~\ref{sec:lagrange}, the OLM algorithm minimizes, at each time step $t$, the approximate Lagrangian defined in \eqref{lag-new} over the space
of probability distributions on the set $\mathcal{A}$ of feasible reservation vectors. Since $|\mathcal{A}|$ grows exponentially with the number of nodes when the local reservation sets have fixed cardinality, the resulting probability vectors become increasingly high-dimensional, making the optimization computationally demanding.

A second scalability bottleneck arises from the evaluation of the constraint cost $C_C(a,b)$, defined in Section~\ref{sec:model-sec}. In particular, computing this cost generally requires solving the job transfer problem
in \eqref{delta-opt-prob}. Since the OLM update involves evaluating
$C_C(a,b^{t-1})$ for all $a\in\mathcal{A}$, this operation can become computationally expensive as the action space grows. One possible approach to
alleviate this burden is to precompute and store the reservation and constraint costs in lookup tables of sizes $|\mathcal{A}|$ and $|\mathcal{A}|^2$, respectively. Although this avoids repeated evaluations
of the transfer optimization problem, the required storage grows rapidly with
the size of the action space, making this approach impractical for large-scale systems. To address these limitations, we seek reduced-order representations of the reservation cost $C_R(a)$ and the constraint cost $C_C(a,b)$, together with a lower-dimensional parameterization of the reservation probability distribution. To this end, we propose a fuzzy
reduced-order formulation of OLM based on a Takagi--Sugeno fuzzy inference
system (TS-FIS). A brief introduction to Takagi--Sugeno fuzzy systems is
provided in Appendix~\ref{sec:ml_method}.

The main idea behind the Fuzzy Online Lagrange Multipliers (FOLM) approach is
to approximate the reservation and constraint cost functions using
parameter vectors $\theta_R$ and $\theta_C(b)$, respectively. These approximations are incorporated into a reduced-order formulation of the Lagrangian, in which the optimization is performed over a rule-probability
vector rather than directly over the full probability distribution on
$\mathcal{A}$. The resulting rule-probability vector is subsequently mapped to executable reservation decisions.

The remainder of this section describes the construction of the fuzzy cost
approximations, their incorporation into the reduced-order Lagrangian, and the resulting FOLM algorithm.

\subsection{Fuzzy representation of the reservation cost}
\label{ssec:fuzzy_CR_main}

The reservation cost $C_R(a)$ is defined over the potentially high-dimensional reservation space $\mathcal{A}$. Although this cost can be evaluated directly for a given reservation vector, its use within the full-dimensional OLM optimization requires considering all feasible reservations.
To obtain a compact representation compatible with a reduced-order formulation, we approximate $C_R$ using a zero-order Takagi--Sugeno fuzzy
inference system (TS-FIS), as described in Appendix~\ref{sec:ml_method}.

In this representation, each fuzzy rule corresponds to a region of the reservation space and is associated with a scalar consequent. Collecting these consequents yields the parameter vector $\theta_R=[c_1^R,\ldots,c_{L_R}^R]^\top$, where $L_R$ denotes the number of fuzzy rules. The construction of the rule base and the corresponding membership functions is detailed in Appendix~\ref{app:ml_method}. For any reservation vector $a\in\mathcal{A}$, the TS-FIS computes a vector of normalized rule activations
$\Phi(a)\in\mathbb{R}^{L_R}$, satisfying $\Phi_i(a)\geq0,\qquad
\sum_{i=1}^{L_R}\Phi_i(a)=1$. The reservation cost is approximated by
\begin{equation}
\widehat{C}_R(a)=\Phi(a)^\top\theta_R.
\label{eq:fuzzy_CR}
\end{equation}
In the FOLM approach, the optimization variable is a probability vector
$\mathbf{P}^t$ defined over the fuzzy rules, rather than a probability
distribution over individual reservations. We use the following reduced-order
surrogate for the expected reservation cost:
\begin{equation}
\widehat{\mathcal{C}}_R(\mathbf{P}^t)
=\mathbf{P}^{t\top}\theta_R.
\label{eq:fuzzy_CR_expectation}
\end{equation}
This expression is linear in the rule-probability vector and can be evaluated without explicitly enumerating the reservation space. Its relationship
to the expected cost under the induced reservation policy depends on the mapping from fuzzy rules to reservation decisions. The rule-probability vector belongs to the probability simplex
\begin{equation}
\Delta_{L_R}
=
\Big\{
\mathbf{P}\in\mathbb{R}^{L_R}:
P_i\geq0,\;
\sum_{i=1}^{L_R}P_i=1
\Big\}.
\label{eq:simplex_def}
\end{equation}
The vector $\mathbf{P}^t$ is updated through the reduced-order Lagrangian
introduced in Section~\ref{ssec:fuzzy_lagrangian_main}.

\subsection{Fuzzy representation of the constraint cost}
\label{ssec:fuzzy_CC_main}

The constraint cost $C_C(a,b)$ depends jointly on the reservation vector $a$ and the request vector $b$. To approximate this dependence, we employ a zero-order Takagi--Sugeno fuzzy inference system (TS-FIS) defined over the concatenated input vector $(a,b)$. Each joint fuzzy rule corresponds to a region of the reservation-request space and is associated with a scalar consequent. We consider a product-structured rule base, combining $L_R$ reservation-side fuzzy rules with $L_B$ request-side fuzzy rules. Let $\Phi(a)\in\mathbb{R}^{L_R}$ and $\Phi_B(b)\in\mathbb{R}^{L_B}$ denote the corresponding normalized activation vectors. Collecting the joint rule consequents into a matrix $\Theta_C\in\mathbb{R}^{L_R\times L_B}$, the resulting fuzzy approximation takes the form
\begin{equation}
\widehat{C}_C(a,b)
=
\Phi(a)^\top\Theta_C\Phi_B(b).
\label{eq:fuzzy_CC_joint}
\end{equation}

For any fixed request vector $b$, define the request-conditioned coefficient vector
\begin{equation}
\theta_C(b)=\Theta_C\Phi_B(b)
\in\mathbb{R}^{L_R}.
\label{eq:fuzzy_CC_conditional}
\end{equation}
Consequently, the joint fuzzy model admits the following representation in the
reservation-side fuzzy basis:
\begin{equation}
\widehat{C}_C(a,b)
=
\Phi(a)^\top\theta_C(b).
\label{eq:fuzzy_CC}
\end{equation}
Importantly, this representation uses the same reservation-side fuzzy basis $\Phi(a)$ as the reservation-cost approximation introduced in Section~\ref{ssec:fuzzy_CR_main}. Thus, for a fixed request, both cost components can be represented using vectors of dimension $L_R$.

In the FOLM framework, we use the following reduced-order surrogate for
the constraint cost:
\begin{equation}
\widehat{\mathcal{C}}_C(\mathbf{P}^t,b)
=
\mathbf{P}^{t\top}\theta_C(b).
\label{eq:fuzzy_CC_expectation}
\end{equation}
The request-conditioned coefficient vector is computed from the fuzzy model, and the resulting expression is linear in the rule-probability vector $\mathbf{P}^t$. During the online optimization, the previously observed request $b^{t-1}$ is used, consistently with the OLM formulation in Section~\ref{sec:lagrange}. Together, the vectors $\theta_R$ and $\theta_C(b)$ provide reduced-order surrogates for the reservation and constraint costs, respectively. These representations will be incorporated into the reduced-order Lagrangian in Section~\ref{ssec:fuzzy_lagrangian_main}.

\subsection{Fuzzy reduced Lagrangian formulation}
\label{ssec:fuzzy_lagrangian_main}

Using the fuzzy cost representations introduced in Sections~\ref{ssec:fuzzy_CR_main} and \ref{ssec:fuzzy_CC_main}, we define the reduced-order surrogate Lagrangian
\begin{equation}
\hat{\mathcal L}^t(\mathbf P,\lambda_t) =\mathbf P^\top\theta_R+
\lambda_t\big(
\mathbf P^\top\theta_C(b^{t-1})-v
\big),
\label{eq:FOLM_lagrangian_main}
\end{equation}
where $\mathbf P\in\Delta_{L_R}$ is a probability vector over the $L_R$ fuzzy rules and $\lambda_t\geq0$ is the Lagrange multiplier. This formulation replaces the full-dimensional expected costs in the OLM Lagrangian with linear
cost surrogates in the fuzzy-rule space. The rule-probability vector $\mathbf P^t$ defines a stochastic policy over fuzzy regions of the reservation space. To generate an executable reservation decision, this distribution is mapped
to the original action space using the fuzzy-rule activation functions. Specifically, an induced probability mass function over $\mathcal A$ is
defined by
\begin{equation}
\widehat P^t(a)
=
\frac{\displaystyle\sum_{l=1}^{L_R}
P_l^t\,\varphi_l(a)}
{\displaystyle\sum_{a'\in\mathcal A}
\sum_{l=1}^{L_R}P_l^t\,\varphi_l(a')},
\label{eq:action_pmf}
\end{equation}
where $\varphi_l(a)$ denotes the normalized firing strength of rule $l$ for reservation $a$, as defined in \eqref{eq:firing_strength}. Although \eqref{eq:action_pmf} defines a valid probability distribution over $\mathcal A$, its direct evaluation would require enumerating all feasible reservations. To avoid this computational burden, define
\[
w_l=\sum_{a\in\mathcal A}\varphi_l(a),
\]
where $w_l>0$ for each rule retained in
the fuzzy model. Then
\begin{equation}
\widehat P^t(a)
=
\sum_{l=1}^{L_R}
\frac{P_l^t w_l}
{\sum_{k=1}^{L_R}P_k^t w_k}
\frac{\varphi_l(a)}{w_l}.
\label{eq:action_pmf_mixture}
\end{equation}
This identity provides an exact two-stage sampling procedure. First, a fuzzy rule $l$ is selected with probability proportional to $P_l^t w_l$. Conditional on the selected rule, a reservation vector $a^t$ is sampled
according to the probability distribution $\varphi_l(a)/w_l$. For the membership functions described in Appendix~\ref{ssec:ts_fis}, the normalized
firing strengths factorize as $\varphi_l(a)
=
\prod_{n=1}^N\psi_{n,k_n}(a_n)$, where rule $l$ corresponds to the membership indices $(k_1,\ldots,k_N)$. Consequently,
\begin{align*}
w_l=
\sum_{a\in\mathcal A}
\prod_{n=1}^N\psi_{n,k_n}(a_n)=
\prod_{n=1}^N
\sum_{a_n\in\mathcal A_n}
\psi_{n,k_n}(a_n).
\end{align*}
The conditional reservation distribution therefore factorizes as
\begin{equation}
\frac{\varphi_l(a)}{w_l}
=
\prod_{n=1}^N
\frac{\psi_{n,k_n}(a_n)}
{\displaystyle\sum_{x\in\mathcal A_n}
\psi_{n,k_n}(x)}.
\label{eq:conditional_reservation}
\end{equation}
Thus, once a fuzzy rule has been selected, the reservation components can be sampled independently across servers. With precomputed normalization constants and categorical weights, the two-stage sampling
procedure requires $O(L_R+\sum_{n=1}^N m_n)$ operations per time slot, rather than explicitly constructing the distribution over all $|\mathcal A|$
reservation vectors.

It is important to distinguish the rule-probability vector $\mathbf P^t$
from the induced action distribution $\widehat P^t$. In general, the linear
cost surrogates $\mathbf P^{t\top}\theta_R$ and $\mathbf P^{t\top}\theta_C(b)$ need not coincide exactly with the expected costs
under $\widehat P^t$. The fuzzy Lagrangian is therefore interpreted as a reduced-order surrogate optimization objective. At each time step $t\geq2$, the rule-probability vector $\mathbf P^t$ is updated by minimizing the fuzzy
Lagrangian \eqref{eq:FOLM_lagrangian_main} using a proximal step,
\begin{equation}
\mathbf P^t
=
\argmin_{\mathbf P\in\Delta_{L_R}}
\left(
\hat{\mathcal L}^t(\mathbf P,\lambda_t)
+
\frac{1}{2\alpha}
\|\mathbf P-\mathbf P^{t-1}\|^2
\right),
\label{eq:FOLM_update_main}
\end{equation}
where $\alpha>0$ controls the magnitude of successive changes in the
rule-probability vector. Since the fuzzy Lagrangian is linear in $\mathbf P$, the proximal update can equivalently be expressed as
\begin{equation}
\mathbf P^t
=
\Pi_{\Delta_{L_R}}
\left(
\mathbf P^{t-1}
-\alpha\big(
\theta_R+
\lambda_t\theta_C(b^{t-1})
\big)
\right),
\label{eq:FOLM_projection_main}
\end{equation}
where $\Pi_{\Delta_{L_R}}$ denotes the Euclidean projection onto the
probability simplex $\Delta_{L_R}$.  The Lagrange multiplier is updated
by projected ascent,
\begin{equation}
\lambda_{t+1}
=
\bigg[
\lambda_t+
\mu\big(
\mathbf P^{t\top}\theta_C(b^{t-1})-v
\big)
\bigg]^+,
\label{eq:FOLM_lambda_main}
\end{equation}
where $\mu>0$ is the multiplier step size. The updates \eqref{eq:FOLM_projection_main} and \eqref{eq:FOLM_lambda_main}, together with the two-stage reservation sampling procedure, define the Fuzzy
Online Lagrange Multipliers (FOLM) algorithm summarized in
Algorithm~\ref{al:algorithm_2}. The construction and training of the
fuzzy cost parameters $\theta_R$ and $\Theta_C$ are described in
Appendix~\ref{app:ml_method}.

\begin{algorithm}[t]
\caption{Fuzzy Online Lagrange Multipliers (FOLM)}
\label{al:algorithm_2}
\begin{algorithmic}[1]
\Require Proximal weight $\alpha>0$, multiplier step size $\mu>0$, threshold $v>0$, horizon $T\in\mathbb N^*$
\Require Reservation-cost consequent vector $\theta_R\in\mathbb R^{L_R}$
(offline-trained)
\Require Constraint-cost consequent matrix $\Theta_C\in\mathbb R^{L_R\times L_B}$ (offline-trained), with $\theta_C(b)=\Theta_C\Phi_B(b)$
\Require Rule membership functions $\varphi_l(a)$, $l=1,\ldots,L_R$, and precomputed normalization constants $w_l=\sum_{a\in\mathcal A}\varphi_l(a)$
\State \textbf{Initialize:}
$\lambda_1\gets0$,
$\mathbf P^0\gets
[1/L_R,\ldots,1/L_R]^\top$
\For{$t=1,\ldots,T$}
    \If{$t=1$}
        \State $\mathbf P^1\gets\mathbf P^0$
        \State $\lambda_2\gets\lambda_1$
    \Else
        \State Compute $\theta_C(b^{t-1})\gets\Theta_C\Phi_B(b^{t-1})$
        \State Define reduced cost vector $g^t\gets
        \theta_R+\lambda_t\theta_C(b^{t-1})$
        \State \textbf{Rule-probability update:}
        \Statex \hspace{0.5cm}
        $\mathbf P^t\gets
        \Pi_{\Delta_{L_R}}
        \left(\mathbf P^{t-1}-\alpha g^t\right)$
        \State \textbf{Multiplier update:}
        \Statex \hspace{0.5cm}
        $\lambda_{t+1}\gets
        \left[
        \lambda_t+
        \mu\big(
        \mathbf P^{t\top}\theta_C(b^{t-1})-v
        \big)
        \right]^+$
    \EndIf
    \State \textbf{Two-stage reservation sampling:}
    \State Sample fuzzy rule $l$ with probability
    $\displaystyle
    \frac{P_l^t w_l}
    {\sum_{k=1}^{L_R}P_k^t w_k}$
    \State Sample reservation $a^t$ according to $\varphi_l(a)/w_l$, using independent draws across servers
    \State Observe request $b^t$ and incur the corresponding costs
\EndFor
\end{algorithmic}
\end{algorithm}

\section{Numerical Experiments}
\label{sec:results}

We evaluate OLM (Algorithm~\ref{al:algorithm_1}) and FOLM (Algorithm~\ref{al:algorithm_2}) on the three-node network of Fig.~\ref{fig:model}.

\subsection{Simulation Setup}
\label{ssec:setup}

\paragraph*{Network and costs}
Each server can reserve $a_n\in\{0,\ldots,10\}$ resource units, yielding $|\mathcal A|=11^3=1331$ reservation vectors. Requests $b_n^t$ take values
in the same set. The cost functions are quadratic: $f_n^R(a_n)=0.05a_n^2$,
$f_n^V(x)=0.05x^2$, and $f_{n,m}^T(\delta)=c_{nm}\delta^2$, with $c_{12}=c_{21}=c_{23}=c_{32}=0.02$ and $c_{13}=c_{31}=0.03$. The constraint costs $C_C(a,b)$ are computed by solving~\eqref{delta-opt-prob} for all
$|\mathcal A|^2=1{,}771{,}561$ reservation-request pairs. We set $v=0.1$ and $\Theta=15$, satisfying Assumption~\ref{ass-1}. Indeed, $a=(10,10,10)$
incurs zero constraint cost for every admissible request, and its Dirac distribution satisfies the Slater condition with $\eta=v=0.1$.

\paragraph*{Request scenarios}
We consider three scenarios, each with $T=20{,}000$ time slots:
\begin{itemize}
    \item \emph{Correlated:} Transform-Expand-Sample (TES) streams (Appendix~\ref{app:tes}) with $\xi=0.05$ and Poisson means $(2,3,1)$,
    yielding empirical lag-one autocorrelations of approximately $0.9$ at each node.

    \item \emph{Uncorrelated:} TES streams with the same marginal distributions and $\xi=0.5$, yielding empirical lag-one autocorrelations below $0.005$.

    \item \emph{Adversarial:} At each slot, an adaptive adversary selects a request vector assigned minimum probability by the current reservation policy, breaking ties uniformly. The probabilities are given by
    $P^t$ for OLM and $\widehat P^t$ for FOLM. Requests are selected after the policy is determined but before the reservation is sampled. Thus, the adversarial sequences generally differ between algorithms.
\end{itemize}

\paragraph*{Algorithms and parameters}

FOLM uses $M=7$ triangular membership functions per input, yielding $L_R=7^3=343$ reservation-side rules. The least-squares estimates~\eqref{eq:ls_closed_form} yield root-mean-square fitting errors of $0.017$ for $C_R$ (range $[0,15]$) and $0.039$ for $C_C$ (mean $0.89$). These errors concern pointwise cost approximations, not necessarily the expected costs under the induced FOLM policy. Both algorithms are initialized with uniform distributions and $\lambda_1=\lambda_2=0$. For $K=\lfloor T^\varepsilon\rfloor$, we choose $\alpha=T^{-0.5}$ and $\mu=T^{-\varepsilon-0.01}$, with $\varepsilon\in\{0.1,0.5,0.9\}$, satisfying Remark~\ref{rem:params}. Table~\ref{tab:params} reports the corresponding values. Each horizon $T\in\{1{,}000,2{,}000,\ldots,20{,}000\}$ is simulated
separately, with reinitialized algorithms and horizon-dependent step sizes. For the comparisons in Sections~\ref{ssec:res_comp}--\ref{ssec:res_eps}, we use a modified multiplier update based on the previously incurred constraint cost:
\begin{equation}
\lambda_{t+1}
=
\left[
\lambda_t+
\mu\big(C_C(a^{t-1},b^{t-1})-v\big)
\right]^+.
\label{eq:lambda_observed}
\end{equation}
Unlike the original updates~\eqref{lamb-func-new} and~\eqref{eq:FOLM_lambda_main}, which use expected or surrogate costs, this update provides direct feedback from observed constraint costs, potentially
mitigating fuzzy approximation errors. The primal updates remain unchanged. Since the theoretical guarantees concern the original OLM algorithm, Section~\ref{ssec:res_bounds} evaluates its bounds using the original update~\eqref{lamb-func-new}.

\begin{table}[t]
\centering
\caption{Benchmark windows and dual step sizes at
$T=20{,}000$, with $\mu=T^{-\varepsilon-0.01}$
and $\alpha=T^{-0.5}=7.07\times10^{-3}$.}
\label{tab:params}
\begin{tabular}{cccc}
\hline
$\varepsilon$
& $K=\lfloor T^\varepsilon\rfloor$
& $\gamma$
& $\mu=T^\gamma$ \\
\hline
$0.1$ & $2$ & $-0.11$ & $0.336$ \\
$0.5$ & $141$ & $-0.51$ & $6.40\times10^{-3}$ \\
$0.9$ & $7{,}428$ & $-0.91$ & $1.22\times10^{-4}$ \\
\hline
\end{tabular}
\end{table}

\paragraph*{Performance measures}

At each slot, we draw ten independent reservations $a^{t,1},\ldots,a^{t,10}$ from $P^t$ for OLM or $\widehat P^t$ for FOLM, and compute
\[
\bar C_R(t)=\frac1{10}\sum_{j=1}^{10}C_R(a^{t,j}),
\qquad
\bar C_C(t)=\frac1{10}\sum_{j=1}^{10}
C_C(a^{t,j},b^t).
\]
We report the time-average reservation and constraint costs, $T^{-1}\sum_{t=1}^T\bar C_R(t)$ and $T^{-1}\sum_{t=1}^T\bar C_C(t)$, together with the normalized Monte Carlo regret
\begin{equation}
\frac{\bar{\tilde R}_T^K}{T}
=
\frac1T\sum_{t=1}^T\bar C_R(t)
-\mathbb E_{P_K^\star}[C_R(a)].
\label{eq:MC_expected_regret}
\end{equation}
This estimates the normalized expected regret $\tilde R_T^K/T$ in~\eqref{stat-reg-K} for OLM, and its counterpart under the induced FOLM policy. The randomized benchmark $P_K^\star$, defined in~\eqref{p-star-stat-K}, is computed
offline by linear programming using the complete request sequence. Under adversarial requests, the sequences and benchmarks may differ between
OLM and FOLM. Except in Section~\ref{ssec:res_bounds}, the regret figures report $\bar{\tilde R}_T^K/T$, while the average constraint cost is compared
with $v$, so that $T^{-1}\sum_{t=1}^T\bar C_C(t)-v$ estimates the normalized signed constraint violation. Section~\ref{ssec:res_bounds} instead examines
the single-sample realized regret $R_T^K$ of Theorem~\ref{coro-reg-lag}, relative to the deterministic benchmark $a_K^\star$. All simulations were performed in MATLAB R2025b on an Intel Core i7-10710U CPU with 16~GB of RAM.

\subsection{OLM versus FOLM}
\label{ssec:res_comp}

\begin{figure}[t]
    \centering
    \includegraphics[width=\columnwidth]
    {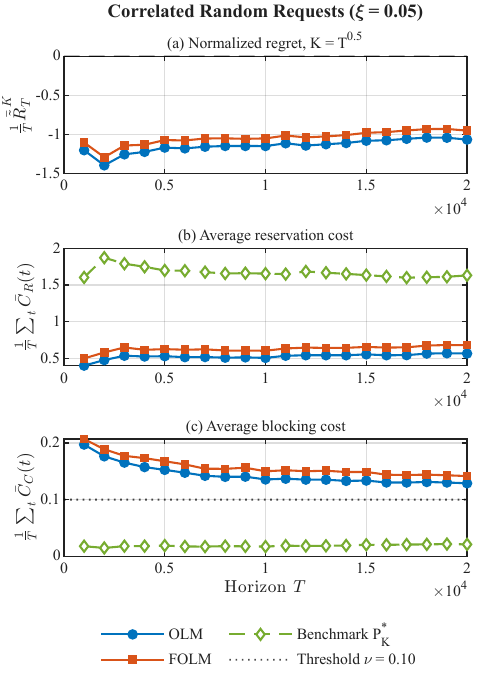}
    \caption{OLM and FOLM under correlated requests ($\xi=0.05$, $\varepsilon=0.5$): (a) normalized Monte Carlo regret, (b) average reservation cost, and (c) average constraint cost versus $T$. The dotted line marks $v=0.1$.}
    \label{fig:perf_cor}
\end{figure}

\begin{figure}[t]
    \centering
    \includegraphics[width=\columnwidth]
    {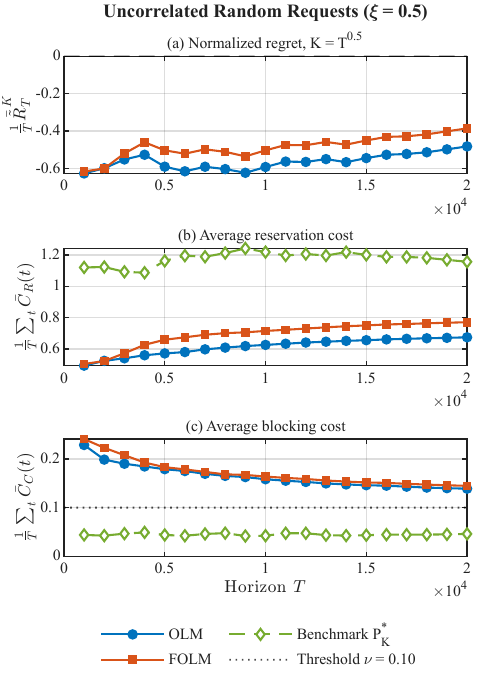}
    \caption{OLM and FOLM under uncorrelated requests ($\xi=0.5$, $\varepsilon=0.5$): (a) normalized Monte Carlo regret, (b) average reservation cost, and (c) average constraint cost versus $T$.
    The dotted line marks $v=0.1$.}
    \label{fig:perf_unc}
\end{figure}

\begin{figure}[t]
    \centering
    \includegraphics[width=\columnwidth]
    {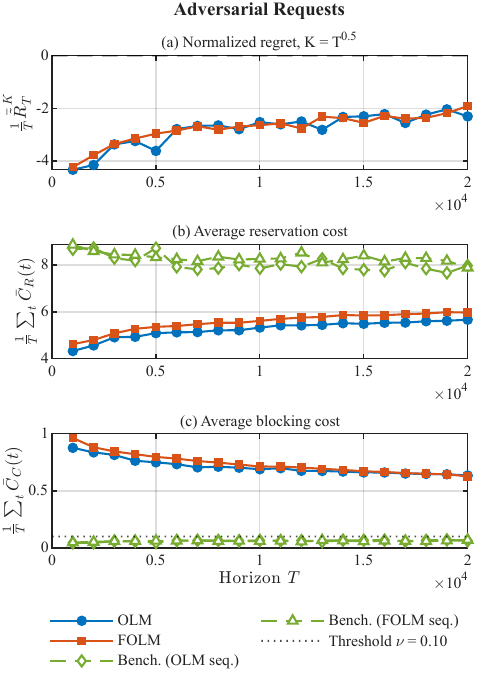}
    \caption{OLM and FOLM under adaptive adversarial requests ($\varepsilon=0.5$): (a) normalized Monte Carlo regret, (b) average reservation cost, and (c) average constraint cost versus $T$. Each algorithm uses its own randomized $K$-benchmark. The dotted line marks $v=0.1$.}
    \label{fig:perf_adv}
\end{figure}

\begin{figure}[t]
    \centering
    \includegraphics[width=\columnwidth]
    {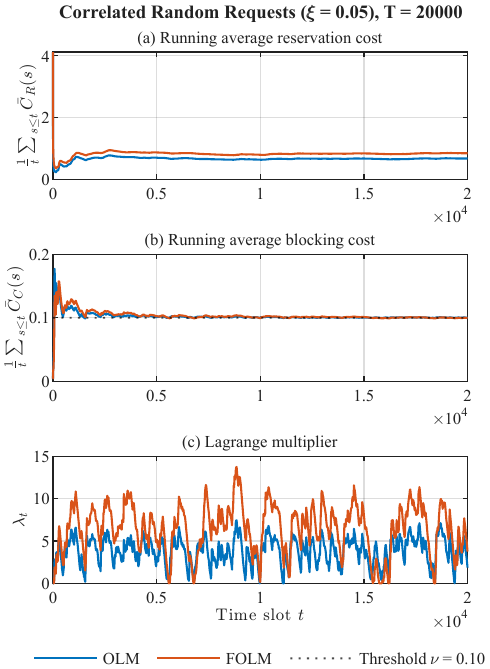}
    \caption{Single-trajectory evolution of OLM and FOLM under correlated requests ($T=20{,}000$, $\xi=0.05$, $\varepsilon=0.1$): running averages of (a) reservation cost and (b) constraint cost, and (c) Lagrange multiplier $\lambda_t$. The dotted line in (b) marks $v=0.1$.}
    \label{fig:comp}
\end{figure}

Figures~\ref{fig:perf_cor}--\ref{fig:perf_adv} compare OLM and FOLM under correlated, uncorrelated, and adaptive adversarial requests, with $\varepsilon=0.5$ and $K=\lfloor T^{0.5}\rfloor$. Figure~\ref{fig:comp}
illustrates the evolution of running average costs and Lagrange multipliers along a single correlated request trajectory of length $T=20{,}000$, with
$\varepsilon=0.1$.

\paragraph*{Random requests}

Under correlated and uncorrelated requests, the average constraint costs decrease with $T$ (Figs.~\ref{fig:perf_cor}(c) and~\ref{fig:perf_unc}(c)), but remain between $0.129$ and $0.145$ at $T=20{,}000$ for $\varepsilon=0.5$, exceeding $v=0.1$ by $29$--$45\%$. This slow constraint regulation is consistent with the small multiplier step $\mu=6.4\times10^{-3}$, approximately $50$ times smaller than for $\varepsilon=0.1$ (Table~\ref{tab:params}). With $\varepsilon=0.1$, the corresponding costs approach the threshold: $0.0999$ and $0.0995$ for OLM and FOLM under correlated requests, and $0.1006$ and $0.1016$
under uncorrelated requests. Figure~\ref{fig:comp} further shows that the running average constraint costs stabilize near $v$, while the multipliers
continue to fluctuate. At $T=20{,}000$ and $\varepsilon=0.5$, the average
reservation costs are $0.57$ (OLM) and $0.68$ (FOLM) under correlated requests, and $0.67$ and $0.77$, respectively, under uncorrelated requests. Thus, FOLM incurs approximately $19\%$ and $15\%$ higher reservation costs, respectively,
while also exhibiting slightly higher constraint costs. This trade-off is consistent with its reduced rule space and the mapping from rule probabilities to reservation decisions in~\eqref{eq:action_pmf}.

\paragraph*{Effect of correlation}

Although both random request scenarios share the same marginal distributions, temporal correlation is associated with approximately $15\%$ and $12\%$ lower reservation costs for OLM and FOLM, respectively, at $T=20{,}000$, along with slightly lower constraint costs. Since both algorithms use the previous request $b^{t-1}$ in their updates, their greater predictive value under correlated
requests may explain the improved performance.

\paragraph*{Adversarial requests}

Under adaptive adversarial requests (Fig.~\ref{fig:perf_adv}), average reservation costs reach $5.7$ for OLM and $6.0$ for FOLM at $T=20{,}000$, while average constraint costs decrease from $0.88$ and $0.96$, respectively, at $T=1{,}000$ to approximately $0.63$ for both, remaining more than six times the threshold $v=0.1$. The adversary selects low-probability requests, which need not maximize constraint costs. FOLM incurs approximately $5\%$ higher
reservation costs, although the algorithms face different adversarial sequences. Normalized regret remains negative throughout (Fig.~\ref{fig:perf_adv}(a)), indicating lower reservation costs than the respective feasible randomized benchmarks. However, substantial constraint violations persist, so negative regret does not imply better performance among feasible policies.

\paragraph*{Regret}

Normalized regret remains negative in all three scenarios (Figs.~\ref{fig:perf_cor}(a)--\ref{fig:perf_adv}(a)). At $T=20{,}000$ and $\varepsilon=0.5$, the values for OLM are $-1.07$, $-0.48$, and $-2.31$ per slot
under correlated, uncorrelated, and adversarial requests, respectively, compared with $-0.95$, $-0.39$, and $-1.91$ for FOLM. The corresponding randomized $K$-benchmarks, which satisfy the constraint over every window of length $K$, incur average reservation costs of $1.63$, $1.16$, and approximately $7.9$, respectively, while maintaining average constraint costs below $v=0.1$. For $\varepsilon=0.1$ ($K=2$ at $T=20{,}000$), the more restrictive benchmark yields average reservation costs between $4.5$ and $12.0$,
with normalized regret between $-3.5$ and $-4.6$. As $T$ increases, regret generally becomes less negative while reservation costs rise and constraint costs decline. Thus, negative regret may reflect lower reservation expenditure before constraint satisfaction is achieved and does not imply superior performance among feasible policies.

\subsection{Comparison with Drift-Plus-Penalty and COLD}
\label{ssec:res_baselines}

We compare OLM with drift-plus-penalty (DPP)~\cite{neely2017online} and cautious online Lagrangian descent (COLD)~\cite{liakopoulos2019}, which use per-slot ($K=1$) and $K$-window benchmarks, respectively. Both methods are implemented on the probability simplex $\mathcal P(\mathcal A)$ using the
randomized embedding of Section~\ref{rand-formulation-sec}. Let $\mathbf c_R=(C_R(a))_{a\in\mathcal A}$ and $\mathbf c_C(b)=(C_C(a,b))_{a\in\mathcal A}$.
Their updates take the form
\begin{align}
P^t
&=\Pi_{\mathcal P(\mathcal A)}
\left(
P^{t-1}
-\frac{V\mathbf c_R+
Q(t)\mathbf c_C(b^{t-1})}
{2\tilde\alpha}
\right),\nonumber\\
Q(t+1)
&=\left[
Q(t)+
\mathbb E_{P^t}[C_C(a,b^{t-1})]-v
\right]^+.
\label{eq:baseline_updates}
\end{align}
Since the expected costs are linear in $P$, these updates coincide with the original OLM updates~\eqref{appro-lag-quad} and~\eqref{lamb-func-new} under
$\lambda_t=Q(t)/V$ and
\[
\alpha=\frac{V}{2\tilde\alpha},
\qquad
\mu=\frac1V.
\]
Thus, with identical initialization and requests, the three original-update implementations differ only in their parameter choices. We use $V=\sqrt T$ and $\tilde\alpha=T$ for DPP, and $V=T^{(1+\varepsilon)/2}$ and $\tilde\alpha=\max\{T,V\sqrt T\}$ for COLD, following~\cite{liakopoulos2019}. All comparisons use $\varepsilon=0.1$, with step sizes and multiplier updates summarized in Table~\ref{tab:baselines}. We also include OLM with its original dual update to distinguish parameter effects from those of the modified feedback~\eqref{eq:lambda_observed}. The random-request scenarios use common request sequences, whereas adaptive adversarial requests may differ between algorithms.

\begin{table}[t]
\centering
\caption{Step sizes and multiplier updates of the compared methods for
$\varepsilon=0.1$. At $T=20{,}000$, $T^{-0.5}\approx7.1\times10^{-3}$,
$T^{-0.11}\approx0.34$, and $T^{-0.55}\approx4.3\times10^{-3}$.}
\label{tab:baselines}
\setlength{\tabcolsep}{5pt}
\begin{tabular}{lccc}
\hline
Method & $\alpha$ & $\mu$
& Multiplier update \\
\hline
OLM
& $T^{-0.5}$
& $T^{-0.11}$
& \eqref{eq:lambda_observed} \\
OLM (original)
& $T^{-0.5}$
& $T^{-0.11}$
& \eqref{lamb-func-new} \\
DPP~\cite{neely2017online}
& $T^{-0.5}/2$
& $T^{-0.5}$
& \eqref{lamb-func-new} \\
COLD~\cite{liakopoulos2019}
& $T^{-0.5}/2$
& $T^{-0.55}$
& \eqref{lamb-func-new} \\
\hline
\end{tabular}
\end{table}

\begin{figure*}[t]
    \centering
    \includegraphics[width=\textwidth]
    {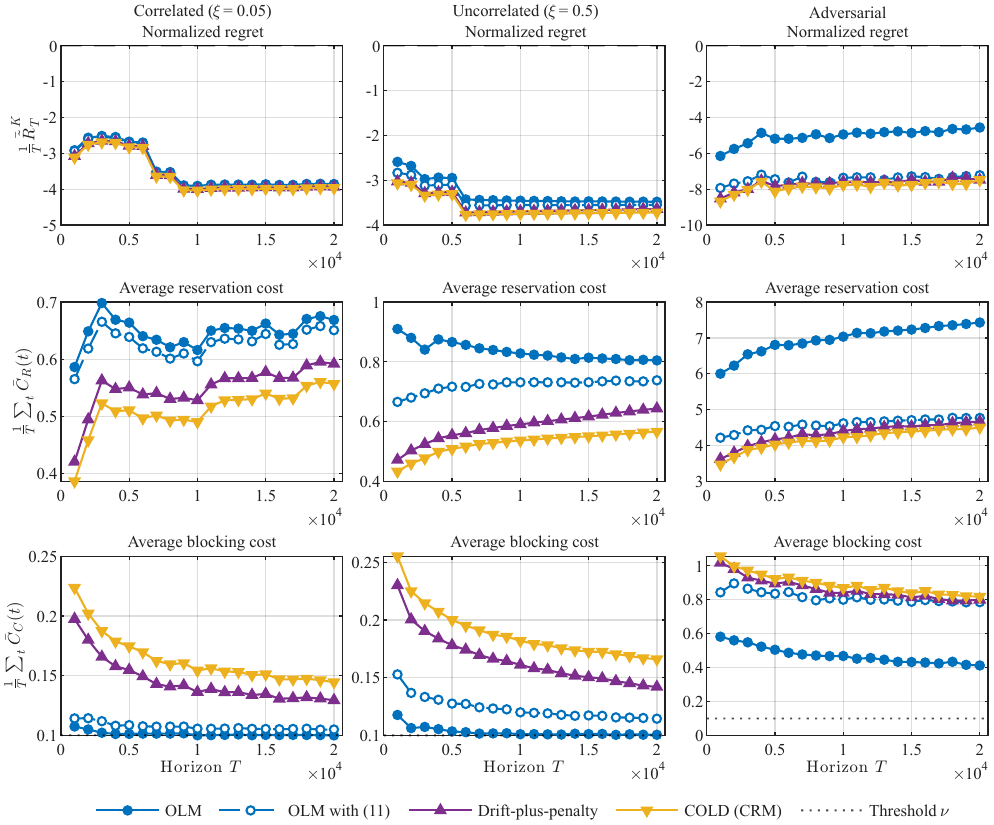}
    \caption{Comparison of OLM, its original-update variant, drift-plus-penalty (DPP), and COLD under correlated, uncorrelated, and adaptive adversarial requests (columns), with
    $\varepsilon=0.1$. The rows show normalized Monte Carlo regret, average reservation
    cost, and average constraint cost versus the horizon $T$. The dotted horizontal
    line indicates the constraint threshold $v=0.1$.}
    \label{fig:baselines}
\end{figure*}

Figure~\ref{fig:baselines} compares the four methods. Under correlated and uncorrelated requests, modified OLM achieves average constraint costs of $0.0999$ and $0.1006$ at $T=20{,}000$, compared with $0.105$ and $0.115$ for original OLM. DPP and COLD exceed the threshold by $29$--$42\%$ and $45$--$66\%$, respectively, consistent with their smaller multiplier steps. They incur lower reservation costs ($0.59$--$0.64$ for DPP and $0.56$--$0.57$ for COLD) than modified OLM ($0.67$--$0.80$), yielding more negative regret
at the expense of greater constraint violations. Under adaptive adversarial requests, modified OLM achieves an average constraint cost of approximately
$0.41$, compared with $0.79$--$0.82$ for the original-update methods. Its reservation cost is higher ($7.4$ versus $4.5$--$4.8$ per slot), illustrating the trade-off between expenditure and constraint regulation. Nevertheless, none
satisfies the constraint in this scenario. The CPU times per slot are comparable, since all four methods use the same simplex-projection structure.

\subsection{Effect of the Benchmark Window and Step Sizes}
\label{ssec:res_eps}

\begin{figure*}[t]
    \centering
    \includegraphics[width=\textwidth]
    {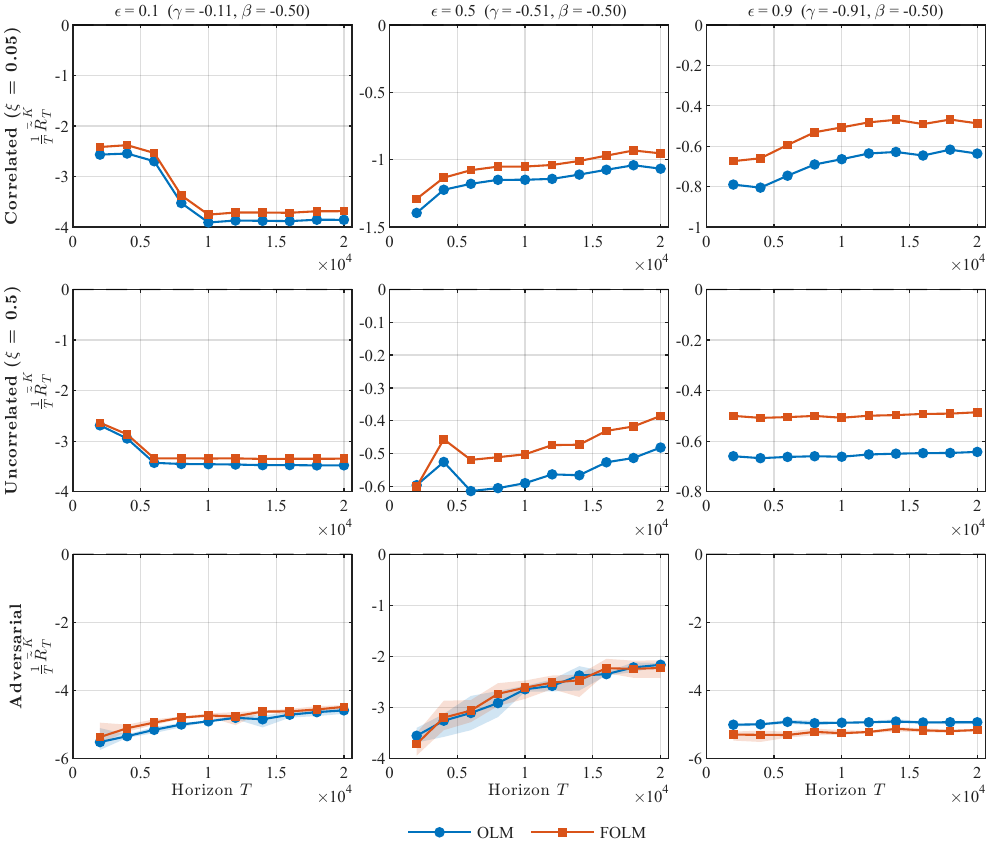}
    \caption{Normalized Monte Carlo regret
    $\bar{\tilde R}_T^K/T$ under correlated,
    uncorrelated, and adversarial requests (rows)
    for $\varepsilon\in\{0.1,0.5,0.9\}$ (columns).}
    \label{fig:res_regret}
\end{figure*}

\begin{figure*}[t]
    \centering
    \includegraphics[width=\textwidth]
    {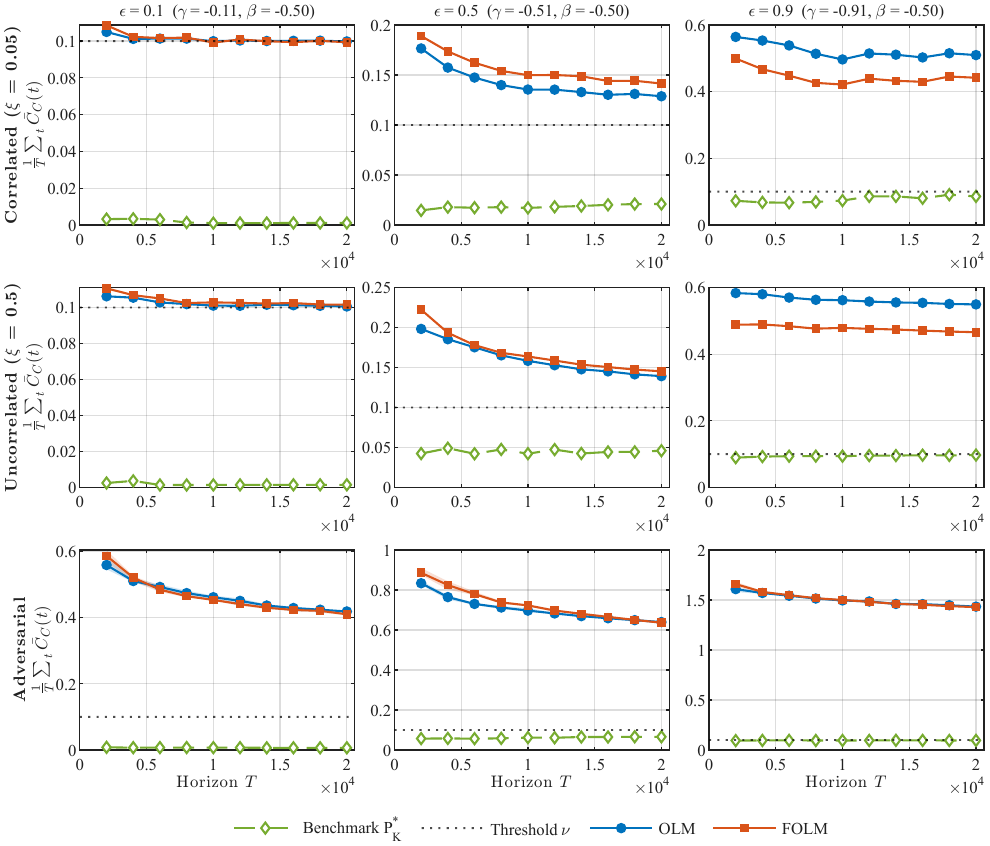}
    \caption{Average constraint costs under the
    three request scenarios (rows) for
    $\varepsilon\in\{0.1,0.5,0.9\}$ (columns),
    with the randomized benchmark $P_K^\star$
    and threshold $v=0.1$.}
    \label{fig:res_blocking}
\end{figure*}

Figures~\ref{fig:res_regret} and~\ref{fig:res_blocking} compare OLM and FOLM for $\varepsilon\in\{0.1,0.5,0.9\}$, using the parameters in Table~\ref{tab:params}. Increasing $\varepsilon$ enlarges the benchmark window
$K=\lfloor T^\varepsilon\rfloor$ while reducing the multiplier step size $\mu=T^{-\varepsilon-0.01}$. Each curve shows the mean of five runs, with shaded
bands indicating the minimum and maximum.

\paragraph*{Effect on the benchmark and regret}

A larger benchmark window relaxes the constraint by allowing averaging over longer intervals. Under correlated requests, the benchmark reservation
cost decreases from $4.53$ ($K=2$) to $1.63$ ($K=141$) and $0.77$ ($K=7{,}428$) at $T=20{,}000$, while normalized OLM regret becomes less negative ($-3.9$, $-1.1$, and $-0.6$, respectively; Fig.~\ref{fig:res_regret}). This trend reflects changes in both the benchmark and online costs, since the step sizes also vary with $\varepsilon$. Regret is not monotonic in $\varepsilon$ under uncorrelated or adversarial requests, highlighting the dependence on both
the benchmark and online decisions. Temporal correlation also affects the benchmark: for $K=141$, its reservation cost is $1.63$ under correlated requests versus $1.16$ under uncorrelated requests, consistent with longer
periods of sustained demand.

\paragraph*{Effect on constraint regulation}

Under the choice $\gamma=-\varepsilon-0.01$, consistent with Remark~\ref{rem:params}, the multiplier step size at $T=20{,}000$ decreases from $0.34$ to $6.4\times10^{-3}$ and $1.2\times10^{-4}$ as $\varepsilon$
increases from $0.1$ to $0.5$ and $0.9$ (Table~\ref{tab:params}). The resulting
constraint regulation weakens substantially: under random requests, average constraint costs are near $v=0.1$ for $\varepsilon=0.1$, around $0.13$--$0.15$ for $\varepsilon=0.5$, and $0.4$--$0.55$ for $\varepsilon=0.9$. In the latter case, they reach $1.4$--$1.5$ under adversarial requests (Fig.~\ref{fig:res_blocking}), while reservation costs under random requests
remain as low as $0.12$--$0.28$. These results illustrate the finite-horizon
trade-off induced by the coupled choice of $K=\lfloor T^\varepsilon\rfloor$ and
$\mu=T^{-\varepsilon-0.01}$: larger $\varepsilon$ allows longer averaging
windows for the benchmark but reduces the multiplier's response to constraint
violations, delaying constraint regulation over the simulated horizons.

\subsection{Numerical Assessment of the Theoretical Bounds}
\label{ssec:res_bounds}

We evaluate the high-probability bounds of Theorems~\ref{coro-const-lag} and~\ref{coro-reg-lag} for $\delta=0.05$, $\varepsilon\in\{0.1,0.5,0.9\}$,
$\Theta=15$, $v=0.1$, and $|\mathcal A|=1{,}331$, over horizons up to $T=10^{15}$. We compare two admissible step-size prescriptions. The experimental choice $\gamma=-\varepsilon-0.01$ and $\beta=-1/2$ yields a slowly decaying regret term of order $T^{-0.01}$, while the normalized constraint-violation bound decays at a rate governed by $T^{\max\{\gamma/2,-(1+\gamma)/2\}}$. Alternatively, balancing the terms $T^{\varepsilon+\gamma}$ and $T^{-(1+\gamma)/2}$, and choosing $\beta$ accordingly, gives
\begin{equation}
\gamma=-\frac{1+2\varepsilon}{3},
\qquad
\beta=-\frac{2+\varepsilon}{3}.
\label{eq:balanced_steps}
\end{equation}
These exponents satisfy Remark~\ref{rem:params} for $0<\varepsilon<1$ and yield normalized bounds of order $O(T^{-(1-\varepsilon)/3})$. This prescription balances asymptotic rates without necessarily minimizing finite-horizon bounds.

\begin{figure*}[t]
    \centering
    \includegraphics[width=\textwidth]
    {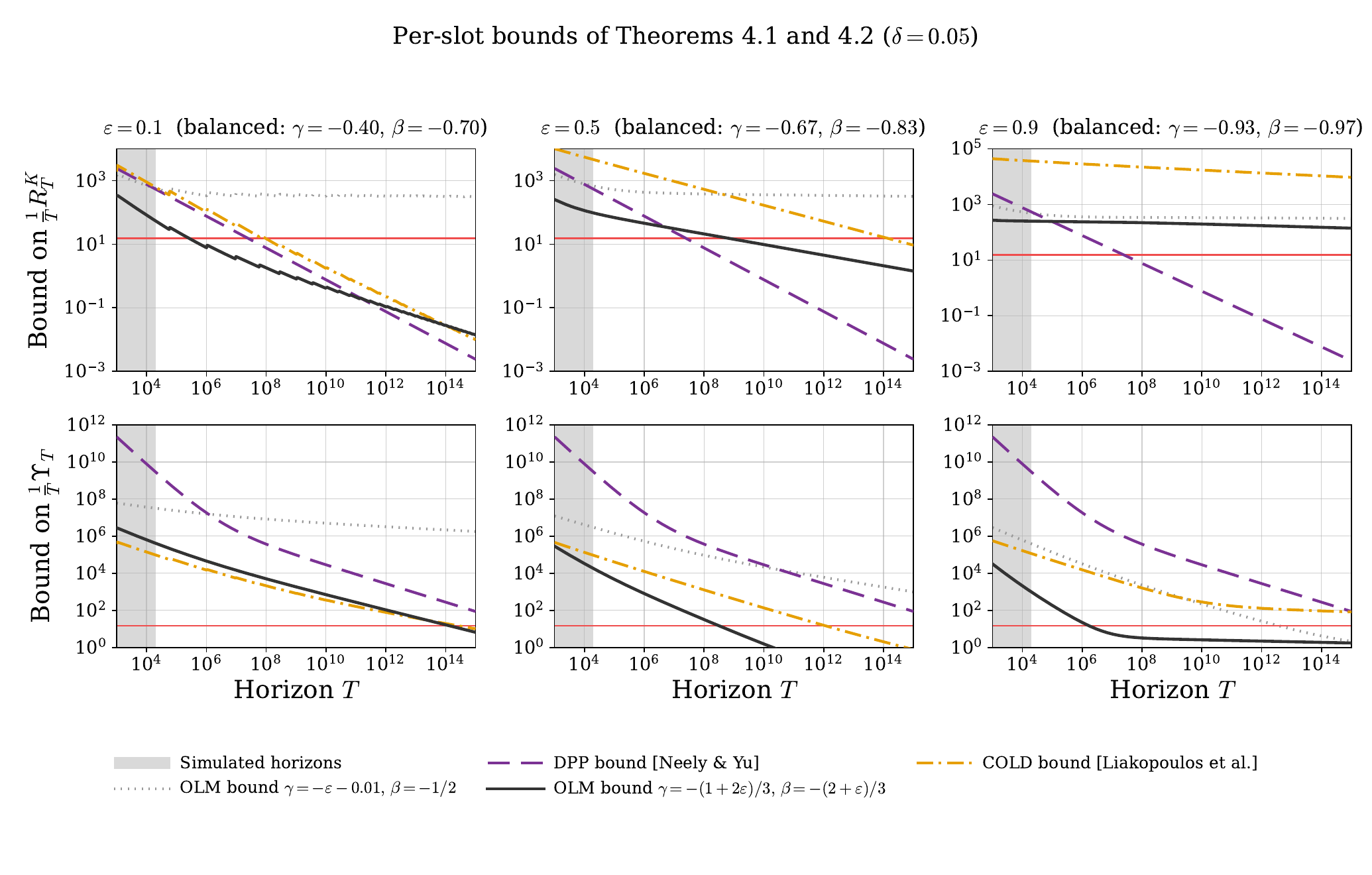}
    \caption{Per-slot high-probability bounds on regret (top) and constraint violation (bottom) for $\varepsilon\in\{0.1,0.5,0.9\}$ (columns) and $\delta=0.05$. Solid black and dotted gray lines show OLM bounds under balanced and experimental step sizes, respectively; dashed purple and dash-dotted orange lines show DPP~\cite{neely2017online} and COLD~\cite{liakopoulos2019}. Red lines mark the elementary upper limits ($15$ and $14.9$); shaded regions indicate $T\leq20{,}000$. The steps for $\varepsilon=0.1$ arise from $K=\lfloor T^{0.1}\rfloor$. Both axes use logarithmic scales.}
    \label{fig:bounds}
\end{figure*}

Figure~\ref{fig:bounds} compares both prescriptions with DPP and COLD and the elementary per-slot upper limits of $15$ for regret and $14.9$ for constraint excess. At $T=20{,}000$, the experimental step sizes yield normalized regret
bounds of approximately $568$, $668$, and $479$ for $\varepsilon=0.1,0.5,0.9$, respectively, and constraint-violation bounds of $2.05\times10^7$, $2.29\times10^6$, and $3.19\times10^5$. The balanced prescription reduces these to $54$, $96$, and $252$ for regret, and $2.58\times10^5$, $1.27\times10^4$,
and $874$ for constraint violation. Nevertheless, all exceed the elementary limits throughout the simulated horizons. At larger horizons, the balanced bounds become informative only gradually. For $\varepsilon=0.1$, the regret bound falls below $15$ near $T=3\times10^5$, whereas the constraint-violation
bound requires $T$ of order $10^{14}$. For $\varepsilon=0.5$, both require horizons of order $10^8$--$10^9$. For $\varepsilon=0.9$, the violation bound becomes informative near $T=2\times10^6$, but the regret bound remains
above $15$ even at $T=10^{15}$. These conservative bounds reflect their
worst-case construction and dependence on $\Theta$, $B$, and $|\mathcal A|$.
Moreover, the balanced prescription targets asymptotic guarantees rather than finite-horizon performance, while the theoretical results apply to the original OLM updates, not the modified dual feedback used in most experiments.

\noindent\textbf{Bounds of the baselines.}

Figure~\ref{fig:bounds} also compares OLM with the theoretical bounds of DPP~\cite{neely2017online} and COLD~\cite{liakopoulos2019}, using the parameters of Section~\ref{ssec:res_baselines}. For the probability-simplex formulation, we set $F=\Theta=15$,
\[
G=\max\left\{\|\mathbf c_R\|,
\max_{b\in\mathcal A}\|\mathbf c_C(b)\|\right\}
\approx218,
\quad D=\sqrt{2}, \quad \eta=v=0.1,
\]
where $G$ bounds the cost gradients, $D$ is the simplex diameter, and $\eta$ is the Slater margin. Let $B_{\mathrm b}=(F+GD)^2/2$ and $\alpha_{\mathrm b}$ denote the baseline regularization parameter. For DPP, with $V=\sqrt T$ and
$\alpha_{\mathrm b}=T$, the normalized regret and constraint-violation bounds
from~\cite[Theorems~1 and~3]{neely2017online} are
\begin{align}
\frac{R_T^1}{T}
&\leq
\frac{B_{\mathrm b}}{V}
+\frac{VG^2}{2\alpha_{\mathrm b}}
+\frac{\alpha_{\mathrm b}D^2}{VT},
\label{eq:dpp_reg_bound}\\
\frac{\Upsilon_T}{T}
&\leq
\frac{\vartheta V}{T}
+\frac{G^2}{4V}
+\frac{G^2(1+\vartheta)^2}{4V},
\label{eq:dpp_viol_bound}
\end{align}
where
\[
\begin{aligned}
\vartheta=\max\bigg\{
&\delta_0,\,
\frac{B_{\mathrm b}+R_0V}{\eta V}
+\frac{\alpha_{\mathrm b}D^2}
{\eta V(V+1)}\\
&+\frac{\delta_0(V+2)}{2V}
\bigg\},
\end{aligned}
\]
with $\delta_0=F+DG$ and $R_0=VG^2/(2\alpha_{\mathrm b})+2F$. For COLD, we use
$V=T^{(1+\varepsilon)/2}$ and $\alpha_{\mathrm b}=V\sqrt T$, following~\cite[Proposition~1]{liakopoulos2019}. Its normalized regret bound is
\begin{align}
\frac{R_T^K}{T}
\leq {}&
\frac{B_{\mathrm b}K}{V}
+\frac{G^2V}{2\alpha_{\mathrm b}}
+\frac{B_{\mathrm b}(K+1)(2K+1)}
{6VT}
\nonumber\\
&+\frac{D^2\alpha_{\mathrm b}}{VT}
+\frac{2F(K-1)}{T},
\label{eq:cold_reg_bound}
\end{align}
while its constraint-violation bound follows from~\cite[Eq.~(12)]{liakopoulos2019}. Both baseline analyses concern convexified decisions; we incorporate martingale concentration terms to account for sampled reservations under the assumptions of our analysis. At $T=20{,}000$, the per-slot regret bound is approximately $538$ for DPP, versus $619$, $4.56\times10^3$, and $3.60\times10^4$ for COLD at $\varepsilon=0.1,0.5,0.9$, respectively. The corresponding constraint-violation bounds are $2.9\times10^9$ for DPP and $9.7\times10^4$, $9.3\times10^4$, and $1.15\times10^5$ for COLD. As shown in Fig.~\ref{fig:bounds}, balanced OLM bounds are substantially smaller in
several cases, but not uniformly tighter; in particular, COLD has a smaller violation bound at $\varepsilon=0.1$. All bounds exceed the elementary bounded-cost limits over the simulated horizons, reflecting their conservative worst-case constants. Moreover, DPP uses a per-slot feasible comparator ($K=1$), whereas COLD and OLM use $K$-benchmarks. Their guarantees are therefore not directly comparable in strength, and apply to the original updates rather
than the modified dual feedback used in most performance experiments.

\subsection{Computational Cost}
\label{ssec:res_runtime}

Table~\ref{tab:runtime} reports the online CPU times of OLM and FOLM, including distribution and multiplier updates and one reservation draw per slot. Request
generation, cost evaluations, and offline benchmark computation are excluded, as in Table~\ref{tab:scaling}. FOLM reduces per-slot runtime by approximately
$32$--$55\%$, despite both implementations enumerating all $1{,}331$ actions during sampling. Its main advantage is reduced model storage: $L_R^2=117{,}649$
constraint-cost parameters versus $|\mathcal A|^2=1{,}771{,}561$ entries for OLM, whose construction requires solving \eqref{delta-opt-prob} for every reservation-request pair.

\begin{table}[t]
\centering
\caption{Online CPU time over $210{,}000$ slots, including distribution and multiplier updates and one reservation draw per slot.}
\label{tab:runtime}
\begin{tabular}{lcccc}
\hline
& \multicolumn{2}{c}{Total (s)}
& \multicolumn{2}{c}{Per slot ($\mu$s)}\\
Scenario & OLM & FOLM & OLM & FOLM\\
\hline
Correlated
& $8.4$ & $5.4$ & $40$ & $26$\\
Uncorrelated
& $9.0$ & $6.1$ & $43$ & $29$\\
Adversarial
& $14.9$ & $6.7$ & $71$ & $32$\\
\hline
\end{tabular}
\end{table}

To assess scalability, we consider $N=6$ servers with $11$ reservation levels each, yielding $|\mathcal A|=11^6\approx1.77\times10^6$. Since constructing the full constraint-cost table is impractical, we use synthetic cost data and constraint-cost feedback with mean $v$, isolating online updates and sampling from network-cost computation. With $M=7$, FOLM would require $L_R^2=7^{12}\approx1.38\times10^{10}$ consequent parameters. We therefore test
$M=3$ and $M=4$, corresponding to $729$ and $4{,}096$ rules, using both full action-space sampling~\eqref{eq:action_pmf} and the two-stage sampler of Section~\ref{ssec:fuzzy_lagrangian_main}. Table~\ref{tab:scaling} also includes the three-server results.

\begin{table}[t]
\centering
\caption{Online CPU time per slot ($\mu$s) and double-precision cost-model storage for $N=3$ and $N=6$ servers.}
\label{tab:scaling}
\resizebox{\columnwidth}{!}{%
\begin{tabular}{lccc}
\hline
& $N=3$, $M=7$
& $N=6$, $M=3$
& $N=6$, $M=4$\\
\hline
$|\mathcal A|$ / $L_R$
& $1{,}331$ / $343$
& $1.77{\times}10^6$ / $729$
& $1.77{\times}10^6$ / $4{,}096$\\
OLM
& $40$ & $70{,}068$ & $69{,}152$\\
FOLM,~\eqref{eq:action_pmf}
over $\mathcal A$
& $26$ & $36{,}163$ & $63{,}283$\\
FOLM, two-stage draw
& $22$ & $85$ & $433$\\
\hline
OLM table $\mathbf C_C$
& $13.5$ MiB & $22.8$ TiB & $22.8$ TiB\\
FOLM model $(\theta_R,\Theta_C)$
& $0.9$ MiB & $4.1$ MiB & $128$ MiB\\
\hline
\end{tabular}}
\end{table}

For $N=6$, OLM requires approximately $70$ ms per slot, while full action-space FOLM sampling requires $36$--$63$ ms. Two-stage sampling reduces FOLM runtime to $0.085$--$0.433$ ms, a speedup of approximately $160$--$830$ relative to OLM. The fuzzy model requires at most $128$ MiB, compared with $22.8$ TiB
for the full OLM constraint-cost table. These results demonstrate substantial savings in online execution, but do not establish end-to-end scalability: the six-server experiment uses synthetic costs and excludes offline fuzzy-model training. Moreover, avoiding OLM's full cost table would require additional online cost evaluation or approximation, not included in the reported timings.

\section{Discussion and Conclusion}
\label{sec:conclusion}
\label{ssec:discussion}

In this paper, we investigated online resource reservation with discrete decisions, long-term constraints, and requests that are unknown in advance. We developed the Online Lagrange Multipliers (OLM) algorithm, which extends online primal-dual optimization to discrete reservation decisions by optimizing
over probability distributions on the action space. We established finite-horizon high-probability bounds on regret relative to a $K$-benchmark and cumulative constraint violation, without requiring prior knowledge of the request process. Under suitable benchmark-window and step-size conditions, both bounds are sublinear.

To address the scalability limitations of OLM, we introduced the Fuzzy Online Lagrange Multipliers (FOLM) algorithm, which employs a Takagi-Sugeno fuzzy inference system to approximate the cost functions and represent the reservation policy in a lower-dimensional space. Numerical experiments under
correlated, uncorrelated, and adaptive adversarial requests showed that FOLM exhibits performance comparable to OLM, generally at the expense of moderately higher reservation costs. Its reduced cost representation substantially decreases memory requirements, while two-stage sampling improves online
computational efficiency. In the six-server scaling experiment, FOLM was approximately $160$--$830$ times faster per slot than OLM, although the scalability of offline fuzzy-model construction remains to be established.

The experiments also revealed important trade-offs and limitations. Under correlated and uncorrelated requests, both algorithms achieved average constraint costs close to the prescribed threshold when suitable step sizes were selected. However, the benchmark window and step sizes are coupled
through the conditions of Remark~\ref{rem:params}. Under the selected parameterization, larger benchmark windows lead to smaller multiplier steps, potentially delaying finite-horizon constraint regulation. Adaptive adversarial requests pose a greater challenge, with substantial constraint violations
persisting over the simulated horizons. In this setting, negative regret reflects lower reservation expenditure relative to a feasible benchmark, but does not imply satisfaction of the long-term constraint.

Finally, the explicit high-probability bounds remain conservative over the simulated horizons. Moreover, the theoretical guarantees concern the original OLM updates, whereas most numerical performance comparisons employ
the modified multiplier update~\eqref{eq:lambda_observed}. The fuzzy formulation also introduces approximation and policy-representation effects that are not covered by the OLM analysis. Future research will focus on extending the theoretical guarantees to these modifications, deriving tighter problem-dependent bounds, and developing scalable offline fitting procedures, potentially through adaptive rule refinement and hierarchical fuzzy structures.

    
        

\appendices

\section{Proofs}
\label{sec:proofs}

\subsection{On the impossibility of sublinear regret and cumulative constraint violation against a $K=T$ benchmark}
\label{imposs-hind-sec}

We present a counterexample showing that no online algorithm can guarantee both
sublinear regret and sublinear cumulative constraint violation against the
$K=T$ benchmark for every adaptive request sequence. The construction is
motivated by the impossibility results of~\cite{mannor2009} for online
decision-making under sample-path average constraints.

\begin{ex}
Consider a network with a single server ($N=1$) and reservation space
$\mathcal A=\{1,2\}$. The reservation costs are $C_R(1)=1$ and $C_R(2)=2$. Since there are no transfers, the constraint costs consist only of violation costs, given by
\[
C_C(a,b)=
\begin{cases}
2, & (a,b)=(1,2),\\
0, & \text{otherwise}.
\end{cases}
\]
We set the constraint threshold to $v=1$. For a request sequence
$\{b^t\}_{t=1}^T$, define its empirical distribution by $\hat m_b^T
=\frac1T\sum_{t=1}^T
\mathds{1}_{\{b^t=b\}},
\qquad b\in\mathcal A$. For any fixed reservation
$a\in\mathcal A$, $
\frac1T\sum_{t=1}^T C_C(a,b^t)
=\sum_{b\in\mathcal A}
\hat m_b^T C_C(a,b)$. Consequently, the $K=T$ benchmark~\eqref{opt-pb-hind-no-rand} reduces to
\begin{equation}
\begin{aligned}
\min_{a\in\mathcal A}\quad
& C_R(a)\\
\text{subject to}\quad
& \sum_{b\in\mathcal A}
\hat m_b^T C_C(a,b)\leq 1.
\end{aligned}
\label{p-star-b}
\end{equation}
The average constraint costs of the two actions are
\[
\sum_{b\in\mathcal A}
\hat m_b^T C_C(1,b)
=2\hat m_2^T,
\qquad
\sum_{b\in\mathcal A}
\hat m_b^T C_C(2,b)=0.
\]
It follows that the hindsight optimizer satisfies
\[
a^*(\hat m^T)=
\begin{cases}
1, & \hat m_2^T\leq 1/2,\\
2, & \hat m_2^T>1/2.
\end{cases}
\]
In particular, when $\hat m_2^T=1/2$, the optimal per-slot hindsight cost is $1$.
\end{ex}

We now construct an adaptive request sequence for which any online algorithm
with sublinear cumulative constraint violation must incur linear regret
along an infinite subsequence of horizons. Let $\hat p_1^t
=\frac1t\sum_{s=1}^t\mathds{1}_{\{a^s=1\}}$ denote the empirical frequency of reservation $a=1$. The adversary observes past reservation decisions but does not need to observe the current action before selecting the current request. Starting with $t=1$ and $k=0$, the adversary repeats the following two phases:

\begin{enumerate}
\item Generate requests $b^t=2$, incrementing $k$ and $t$ after each request, until $k\geq1$ and $\hat p_1^{t-1}\leq3/4$. Equivalently, continue while
$k=0$ or $\hat p_1^{t-1}>3/4$.

\item Generate exactly $k$ consecutive requests equal to $1$. Then advance $t$ by $k$, reset $k=0$, and return to the first phase.
\end{enumerate}
Let $\Upsilon_T=\sum_{t=1}^T\bigl(C_C(a^t,b^t)-1\bigr)$ denote the cumulative constraint violation. Suppose that the online algorithm satisfies $\Upsilon_T=o(T)$ along the constructed request sequence. We first show that the second phase must occur infinitely often. Otherwise, from some time onward, the adversary would generate only requests equal to $2$. Since $C_C(a,2)=2\mathds{1}_{\{a=1\}}$, this would imply $frac{\Upsilon_T}{T}=2\hat p_1^T-1+O(T^{-1})$. Thus $\Upsilon_T=o(T)$ would require $\hat p_1^T\to1/2$. This contradicts the condition $\hat p_1^{t-1}>3/4$, which would have to hold indefinitely for the first phase to continue. Therefore, the second phase is entered infinitely often. For each cycle $i$, let $t_i$ and $t'_i$ denote the starting times of its first and second phases, respectively. By construction, the two phases of each cycle have the same length $k_i=t'_i-t_i=t_{i+1}-t'_i$. Hence, at the end of every complete cycle, with $T_i=t_{i+1}-1$, exactly half of the requests are equal to $2$: $\hat m_2^{T_i}=\frac12$. The optimal fixed reservation in hindsight is therefore $a^*(\hat m^{T_i})=1$, and its total reservation cost is $T_i$. We next lower-bound the reservation cost incurred by the online algorithm. By the stopping condition of the first phase, $\hat p_1^{t'_i-1}\leq\frac34$. Therefore, the number of times action $1$ is selected during the first $T_i$ slots satisfies
\begin{align*}
\sum_{t=1}^{T_i}
\mathds{1}_{\{a^t=1\}}
&\leq
\frac34(t'_i-1)
+(t_{i+1}-t'_i)\\
&=
\frac34(t'_i-1)+k_i.
\end{align*}
Since $t_i\geq1$, we have $k_i=t'_i-t_i\leq t'_i-1$. Consequently,
\begin{align*}
\sum_{t=1}^{T_i}
\mathds{1}_{\{a^t=1\}}
&\leq
\frac78\bigl((t'_i-1)+k_i\bigr)=\frac78T_i.
\end{align*}
Using
$C_R(a)=2-\mathds{1}_{\{a=1\}}$,
we obtain $\frac1{T_i}
\sum_{t=1}^{T_i}C_R(a^t)
\geq\frac98$. The regret against the $K=T_i$ benchmark is $R_{T_i}^{T_i}
=
\sum_{t=1}^{T_i}C_R(a^t)
-T_i C_R(a^*(\hat m^{T_i}))$. Since $C_R(a^*(\hat m^{T_i}))=1$,
it follows that $\frac{R_{T_i}^{T_i}}{T_i}
\geq\frac18$. As the second phase occurs infinitely often, $T_i\to\infty$, and thus $\limsup_{T\to\infty}
\frac{R_T^T}{T}
\geq\frac18>0$. Therefore, any online algorithm that achieves sublinear cumulative constraint violation along this adaptive request sequence must
fail to achieve sublinear regret against the $K=T$ benchmark. If the algorithm does not satisfy the assumed constraint-violation condition, the simultaneous guarantee already fails. Hence, no online algorithm can guarantee both properties for every adaptive request sequence.

\subsection{Fuzzy Inference Approach}
\label{sec:ml_method}

This subsection describes the Takagi--Sugeno fuzzy inference system used to reduce the dimensionality of the reservation problem, together with the least-squares procedure employed to estimate its parameters.

\subsubsection{Takagi--Sugeno Fuzzy Inference System}
\label{ssec:ts_fis}

We use a zero-order Takagi--Sugeno fuzzy inference system (TS-FIS)~\cite{takagi1985} to approximate functions on $\mathcal A=\prod_{n=1}^N\mathcal A_n$. For each server $n$, we consider $M$ triangular
membership functions with equally spaced centers $c_{n,k}=a_{n,\min}+(k-1)s_n$, where $s_n=(a_{n,\max}-a_{n,\min})/(M-1)$:
\begin{equation}
\psi_{n,k}(a_n)
=\max\left\{1-\frac{|a_n-c_{n,k}|}{s_n},0\right\},
\quad k=1,\ldots,M.
\label{eq:triangular_mf}
\end{equation}
Here, $a_{n,\min}$ and $a_{n,\max}$ denote the smallest and largest admissible reservation levels. Each rule $l=(k_1,\ldots,k_N)$ combines one membership function per server, yielding $L=M^N$ rules. Its normalized firing strength is
\begin{equation}
\varphi_l(a)=
\frac{\prod_{n=1}^N\psi_{n,k_n}(a_n)}
{\sum_{l'}\prod_{n=1}^N\psi_{n,k'_n}(a_n)}.
\label{eq:firing_strength}
\end{equation}
The TS-FIS output is
\begin{equation}
y(a,\mathbf c)
=\Phi(a)^\top\mathbf c,
\quad
\Phi(a)=[\varphi_1(a),\ldots,\varphi_L(a)]^\top,
\label{eq:fis_output}
\end{equation}
where $\mathbf c\in\mathbb R^L$ contains the rule consequents. The membership functions form a partition of unity, so the denominator in~\eqref{eq:firing_strength} equals one. Moreover, at most $2^N$ rules are active for any $a\in\mathcal A$.

\subsubsection{Least-Squares Estimation of the Consequents}
\label{ssec:rls}

Given training samples $\{(a_i,y_i)\}_{i=1}^I$, the consequents are estimated by least squares:
\begin{equation}
\mathbf c=
(\boldsymbol\Phi\boldsymbol\Phi^\top)^{-1}
\boldsymbol\Phi\mathbf y,
\label{eq:ls_generic}
\end{equation}
where $\boldsymbol\Phi=[\Phi(a_1),\ldots,\Phi(a_I)]$ and $\mathbf y=(y_1,\ldots,y_I)^\top$. The expression assumes that $\boldsymbol\Phi\boldsymbol\Phi^\top$ is invertible. The construction and fitting of the FOLM cost models are detailed in Appendix~\ref{app:ls_training}.

\subsection{The \textit{expected} regret and cumulative violations}
As explained in Section \ref{rand-formulation-sec}, the random nature of the online algorithm transforms the regret in \eqref{reg-non-rand} and the cumulative constraint violations \eqref{cumul-constr} into random variables. Thus, we need to define these metrics in terms of expected costs. To this end, let $P^K_* \in \mathcal{P}(\mathcal{A})$ denote the optimal solution to the following optimization problem (analogous to $(\ref{opt-pb-hind-no-rand})$), assuming that the job requests $\{b^t\}_{t=1}^T$ are known in advance:
\begin{equation}
	\begin{split}
		\left\{
		\begin{tabular}{l}
			$\min\limits_{P\in\mathcal{P}(\mathcal{A})} \mathbb{E}_{P}[C_R(a)]$,\\
			subject to: \\
            \quad$\frac{1}{K}\sum\limits_{k=t}^{t+K-1}\mathbb{E}_{P}[C_C(a,b^{k})]\leq v,$ $\forall t=1,..,T-K+1$.
		\end{tabular}
		\right.
		\label{p-star-stat-K}
	\end{split}
\end{equation} 
Then, the \textit{expected regret} of not using $P^K_*$ over horizon $T$ is given by
\begin{equation}
	\begin{split}
		&\tilde{R}^K_T= \sum\limits_{t=1}^T \big( \mathbb{E}_{P^t}[C_R(a)] - \mathbb{E}_{P_*^K}[C_R(a)]\big). 
		\label{stat-reg-K}
	\end{split}
\end{equation} 
Likewise, we define the \textit{total expected constraint violations} over $T$ slots as
\begin{align}
\tilde{\Upsilon}_T=\sum_{t=1}^T\big(\mathbb{E}_{P^t}[C_C(a,b^t)]-v\big).
\label{cumul-const-exp}
\end{align}


\subsection{Technical results}
\label{tec-result}
We begin by establishing some technical results that will be used subsequently. First, define the one-slot drift $\Delta(\lambda_t)=\frac{1}{2}\big(\lambda^2_{t+1}-\lambda_t^2\big)$. Therefore, using the update equation in $(\ref{lag-new})$, one deduces the following result: 
\begin{lem}
	Suppose Assumptions \ref{ass-1} hold. Then, at each slot $t=1,2,\ldots$, one has:  
	\begin{align*}  
		\Delta(\lambda_t) &\leq  B \mu^2+ \mu  \lambda_t \big(\mathbb{E}_{P^t}[C_C(a,b^{t-1})]-v\big),
	\end{align*}
	where $B=\frac{1}{2}  \big(4\Theta^2+v^2 \big)$.
	\label{lag-mult-bound}
\end{lem}

Next, we prove a key upper bound for the drift using a strong convexity argument.  
\begin{lem}
	For every probability distribution $P \in \mathcal{P}(\mathcal{A})$ and every slot $t=2,3\ldots$, the solution $P^t$ generated by Algorithm $\ref{al:algorithm_1}$	satisfies 
	\begin{equation}
		\begin{split}   
	\frac{\Delta(\lambda_{t})}{\mu}&\leq B\mu+ \frac{\alpha|\mathcal{A}| \Theta^2}{8}+\mathbb{E}_{P}[C_R(a)]-\mathbb{E}_{P^{t-1}}[C_R(a)]\\
 &\quad+\frac{1}{2\alpha}\bigg( \|P-P^{t-1}\|^2-\|P-P^{t}\|^2\bigg)\\
&\quad+\lambda_t \big(\mathbb{E}_{P}[C_C(a,b^{t-1})\big]-v\big).
		\label{delta-bound-ineq}
	\end{split}
	\end{equation}
	\label{Delta-bound}
\end{lem}
\proof Define, for all $t=1,2,\ldots$, the sequence of functions   $h_t(P)=\tilde{\mathcal{L}}^{t}(P,\lambda_{t})+\frac{1}{2\alpha} \|P-P^{t-1}\|^2$. It is easy to see that $h_t$ is $\frac{1}{\alpha}$-strongly convex. Moreover, recall that the probability distribution $P^{t}$ given by Algorithm \ref{al:algorithm_1} at time slot $t$ minimizes $h_t(P)$. Therefore, for any $P\in\mathcal{P}(\mathcal{A})$, $h_t(P^{t})\leq h_t(P)-\frac{1}{2\alpha}\|P-P^{t}\|^2$. Therefore,
\begin{align*}  
	&\tilde{\mathcal{L}}^{t}(P^t,\lambda_{t})+\frac{1}{2\alpha} \|P^t-P^{t-1}\|^2\\
	&\leq \tilde{\mathcal{L}}^{t}(P,\lambda_{t})+\frac{1}{2\alpha} \|P-P^{t-1}\|^2-\frac{1}{2\alpha}\|P-P^{t}\|^2.
\end{align*}
By the definition of the approximate Lagrangian function in $(\ref{lag-new})$ one gets
\begin{align*}  
	&\mathbb{E}_{P^t}[C_R(a)]+\frac{1}{2\alpha} \|P^t-P^{t-1}\|^2+\lambda_t \big( \mathbb{E}_{P^t}[C_C(a,b^{t-1})\big]-v \big)\\
	&\leq \mathbb{E}_{P}[C_R(a)]+\frac{1}{2\alpha} \|P-P^{t-1}\|^2-\frac{1}{2\alpha}\|P-P^{t}\|^2\\
&\qquad+\lambda_t \big(\mathbb{E}_{P}[C_C(a,b^{t-1})\big]-v \big). 
\end{align*}  
By Lemma \ref{lag-mult-bound} one gets 
\begin{align*}  
	&\mathbb{E}_{P^t}[C_R(a)]+\frac{1}{2\alpha} \|P^t-P^{t-1}\|^2+\frac{\Delta(t)}{\mu}\\
	&\leq B\mu+ \mathbb{E}_{P}[C_R(a)]+\frac{1}{2\alpha} \|P-P^{t-1}\|^2-\frac{1}{2\alpha}\|P-P^{t}\|^2\\
&\quad+\lambda_t \big(\mathbb{E}_{P}[C_C(a,b^{t-1})\big]-v \big). 
\end{align*}   
Adding and subtracting $\mathbb{E}_{P^{t-1}}[C_R(a)]$ to the left hand side of the last inequality gives   
\begin{align*}  
	&\mathbb{E}_{P^{t-1}}[C_R(a)]+\mathbb{E}_{P^t-P^{t-1}}[C_R(a)]\\
  &\quad+\frac{1}{2\alpha} \|P^t-P^{t-1}\|^2+\frac{\Delta(t)}{\mu}\\
	&\leq B\mu+ \mathbb{E}_{P}[C_R(a)]+\frac{1}{2\alpha} \|P-P^{t-1}\|^2-\frac{1}{2\alpha}\|P-P^{t}\|^2\\
&\quad+\lambda_t \big(\mathbb{E}_{P}[C_C(a,b^{t-1})\big]-v \big).
\end{align*} 

Finally, using Assumption~\ref{ass-1}, we obtain
\begin{align*}
&-\mathbb{E}_{P^t-P^{t-1}}[C_R(a)]
-\frac{1}{2\alpha}\|P^t-P^{t-1}\|^2\\
&=-\sum_{a\in\mathcal A}
(p_a^t-p_a^{t-1})
\left(C_R(a)-\frac{\Theta}{2}\right)
-\frac{1}{2\alpha}\|P^t-P^{t-1}\|^2\\
&\leq
\|P^t-P^{t-1}\|
\sqrt{\sum_{a\in\mathcal A}
\left(C_R(a)-\frac{\Theta}{2}\right)^2}
-\frac{1}{2\alpha}\|P^t-P^{t-1}\|^2\\
&\leq
\frac{\alpha}{2}
\sum_{a\in\mathcal A}
\left(C_R(a)-\frac{\Theta}{2}\right)^2\\
&\leq \frac{\alpha|\mathcal A|\Theta^2}{8}.
\end{align*}
Substituting this inequality into the preceding
drift bound completes the proof.

\carre



\subsection{Proof of Theorem $4.1$}
\label{coro-const-lag-proof}

We first establish an upper bound on the cumulative expected constraint violation defined in \eqref{cumul-const-exp}. This bound will then be combined with a concentration inequality to obtain the high-probability result stated in Theorem~\ref{coro-const-lag}.

\begin{prop} 
Suppose Assumptions \ref{ass-1} hold and let $\lambda_1=0$. Then, for any $T>0$, the total expected violations defined in \eqref{cumul-const-exp} related to Algorithm \ref{al:algorithm_1} satisfies:
     \begin{equation}
     \begin{split}
       \tilde{\Upsilon}_T &\leq \frac{\theta_{T+1}}{\mu}+2\Theta^2 \sqrt{|\mathcal{A}|} \alpha T+4 \Theta^2   \sqrt{ 2\alpha\mu |\mathcal{A}| }T\\
&\quad + 4\alpha  \Theta^2 \sqrt{|\mathcal{A}|} \bigg(\sqrt{ 2B\mu^2}+\sqrt{ \frac{\alpha\Theta^2\mu}{2}}+\sqrt{ 2\mu \Theta}\bigg)T^{3/2}, 
     \label{K-bound-lamb-2}
     \end{split}
 \end{equation}
where, for all $t=1,2,\ldots$,  
  \begin{equation} 
	\begin{split}
		\theta_t&= \sqrt{ \bigg(2B\mu^2+\frac{\alpha\Theta^2\mu}{2}+2\mu \Theta\bigg)t+\frac{2\mu}{\alpha}},
	\end{split}
 \label{theta-def}
\end{equation}
with $B=\frac{1}{2} \big(4\Theta^2+v^2 \big)$, $\alpha,\mu$ are the step sizes, $\Theta,\eta$ are defined in Assumptions \ref{ass-1}, and $v$ is the violation and transport cost threshold. 
\label{Theo-fit} 
\end{prop}  

We divide the proof of Proposition \ref{Theo-fit} into different lemmas. We first prove that the total constraint violations are upper-bounded by the Lagrange multipliers. 

\begin{lem}
Suppose that Assumptions \ref{ass-1} hold. Then, for any $T\geq 2$,
\begin{equation}
\begin{split}
\sum_{t=2}^T
\left(
\mathbb{E}_{P^{t-1}}[C_C(a,b^{t-1})]-v
\right)&\leq \frac{\lambda_{T+1}}{\mu}
+2\alpha\Theta^2|\mathcal{A}|(T-1)\\
&\quad+4\alpha\Theta^2|\mathcal{A}|
\sum_{t=2}^T\lambda_t.
\end{split}
\end{equation}
\label{lem-A.3}
\end{lem}

\proof First, from the Lagrange multipliers update equation $(\ref{lamb-func-new})$, and by setting $\lambda_1=0$, one finds that, for any $t=2,3,\ldots$
 \begin{equation}
     \begin{split}
     &\frac{1}{\mu}(\lambda_{t+1}-\lambda_t)\geq \mathbb{E}_{P^t}[C_C(a,b^{t-1})\big]-v.
     \label{K-bound-lamb}
     \end{split}
 \end{equation}
By adding and subtracting terms, it is found that 
\begin{equation}
    \begin{split}
\mathbb{E}_{P^{t-1}}[C_C(a,b^{t-1})]-v &\leq\frac{1}{\mu}(\lambda_{t+1}-\lambda_t)\\
&\quad-\mathbb{E}_{P^t-P^{t-1}}[C_C(a,b^{t-1})].
\end{split}
\end{equation}
Moreover, the Cauchy-Schwarz inequality gives
\begin{equation}
\begin{split}
    -\mathbb{E}_{P^t-P^{t-1}}&[C_C(a,b^{t-1})]\\
    &\leq \sqrt{\sum_{a\in\mathcal{A}}C^2_c(a,b^{t-1})} \big\|P^t-P^{t-1}\big\|. 
\end{split}
\end{equation}

Now, the update equation \eqref{appro-lag-quad}
is equivalent to
\begin{align}
P^t=\Pi_{\mathcal{P}(\mathcal{A})}
\left(P^{t-1}-\alpha\mathbf{H}_t\right),
\label{p-project}
\end{align}
where $\mathbf{H}_t=(H_t(a_1),\ldots,
H_t(a_{|\mathcal{A}|}))$, with
$H_t(a)=C_R(a)+\lambda_t(C_C(a,b^{t-1})-v)$,
and $\Pi_{\mathcal{P}(\mathcal{A})}$ denotes
the Euclidean projection onto
$\mathcal{P}(\mathcal{A})$. Since the Euclidean projection onto the probability simplex is invariant under constant shifts, the term $-\lambda_t v$ can be omitted from the projection argument. Thus, using the nonexpansiveness of the projection,
\begin{align*}
\|P^t-P^{t-1}\|&\leq \alpha
\sqrt{\sum_{a\in\mathcal{A}}
\left(C_R(a)+\lambda_t C_C(a,b^{t-1})\right)^2}\\
&\leq \alpha\Theta\sqrt{|\mathcal{A}|}
(1+2\lambda_t),
\end{align*}
where the last inequality follows from Assumption~\ref{ass-1}. Moreover, by Assumption~\ref{ass-1},
\begin{align*}
\sqrt{\sum_{a\in\mathcal{A}}
C_C^2(a,b^{t-1})}
\leq 2\Theta\sqrt{|\mathcal{A}|}.
\end{align*}
Consequently,
\begin{align*}
\mathbb{E}_{P^{t-1}}[C_C(a,b^{t-1})]-v
&\leq\frac{1}{\mu}(\lambda_{t+1}-\lambda_t)
+2\alpha\Theta^2|\mathcal{A}|\\
&\quad+4\alpha\Theta^2|\mathcal{A}|\lambda_t.
\end{align*}
Summing over $t=2,\ldots,T$ and using $\lambda_2=0$, we obtain
\begin{align*}
\sum_{t=2}^T
\left(
\mathbb{E}_{P^{t-1}}[C_C(a,b^{t-1})]-v
\right)&\leq\frac{\lambda_{T+1}}{\mu}
+2\alpha\Theta^2|\mathcal{A}|(T-1)\\
&\quad+4\alpha\Theta^2|\mathcal{A}|
\sum_{t=2}^T\lambda_t,
\end{align*}
which concludes the proof.
\carre

The following result establishes an upper bound on the Lagrange multipliers $\lambda_t$.

\begin{lem}
Suppose that Assumptions \ref{ass-1} hold. Then, the Lagrange multipliers $\lambda_t$ defined by the update equation \eqref{lamb-func-new} satisfy
\begin{align}
    \lambda_t\leq\theta_t,
    \mbox{ for any $t=1,2,\ldots$},
    \label{lamb-up-bound}
\end{align}
where
\begin{equation}
\begin{split}
\theta_t
&=\sqrt{
\bigg(
2B\mu^2+
\frac{\alpha|\mathcal{A}|\Theta^2\mu}{4}
+2\mu\Theta
\bigg)t+\frac{2\mu}{\alpha}
}.
\end{split}
\label{thet-def}
\end{equation}
\label{queu-bound-lem}
\end{lem}

\proof
Since $\lambda_1=\lambda_2=0$, the inequality holds for $t=1,2$. Now, let $t\geq2$ and consider the Slater distribution $\tilde P$. By Lemma~\ref{Delta-bound} and Assumption~\ref{ass-1}, we obtain
\begin{equation}
\begin{split}
\frac{\Delta(\lambda_t)}{\mu}
&\leq B\mu+
\frac{\alpha|\mathcal{A}|\Theta^2}{8}
+\Theta-\eta\lambda_t\\
&\quad+
\frac{1}{2\alpha}
\bigg(
\|\tilde P-P^{t-1}\|^2
-\|\tilde P-P^t\|^2
\bigg).
\label{Delt-bound}
\end{split}
\end{equation}

Summing \eqref{Delt-bound} over $t=2,\ldots,T'$ for any $T'\geq2$
yields
\begin{align*}
\frac{1}{2\mu}
\left(\lambda_{T'+1}^2-\lambda_2^2\right)
&\leq
\bigg(
B\mu+
\frac{\alpha|\mathcal{A}|\Theta^2}{8}
+\Theta
\bigg)(T'-1)\\
&\quad-\eta\sum_{t=2}^{T'}\lambda_t\\
&\quad+\frac{1}{2\alpha}
\bigg(
\|\tilde P-P^1\|^2
-\|\tilde P-P^{T'}\|^2
\bigg).
\end{align*}

Since $\lambda_2=0$, $\lambda_t\geq0$, and $\eta>0$, and since the squared
Euclidean distance between two probability distributions is at most $2$, we deduce
\begin{align*}
\frac{\lambda_{T'+1}^2}{2\mu}
&\leq
\bigg(
B\mu+
\frac{\alpha|\mathcal{A}|\Theta^2}{8}
+\Theta
\bigg)(T'-1)
+\frac{1}{\alpha}.
\end{align*}

Therefore,
\begin{align*}
\lambda_{T'+1}
&\leq
\sqrt{
\bigg(
2B\mu^2+
\frac{\alpha|\mathcal{A}|\Theta^2\mu}{4}
+2\mu\Theta
\bigg)(T'-1)
+\frac{2\mu}{\alpha}
}\\
&\leq\theta_{T'+1},
\end{align*}
which completes the proof.
\carre

We are now ready to complete the proof of Proposition~\ref{Theo-fit}. First, combining Lemmas~\ref{lem-A.3} and~\ref{queu-bound-lem}, and using
$C_C(a,b)\leq 2\Theta$, gives
\begin{align*}
\tilde{\Upsilon}_T
&\leq \frac{\theta_{T+1}}{\mu}
+2\alpha\Theta^2|\mathcal{A}|(T-1)\\
&\quad+4\alpha\Theta^2|\mathcal{A}|
\sum_{t=2}^T\lambda_t
+2\Theta-v.
\end{align*}
Here, the last term accounts for the constraint cost at time slot $T$. Moreover, by \eqref{lamb-up-bound} and the inequality $\sqrt{x+y}\leq\sqrt{x}+\sqrt{y}$, we obtain
\begin{align*}
\sum_{t=2}^T\lambda_t
&\leq
\sqrt{
2B\mu^2+
\frac{\alpha|\mathcal{A}|\Theta^2\mu}{4}
+2\mu\Theta
}
\sum_{t=2}^T\sqrt{t}\\
&\quad+\sqrt{\frac{2\mu}{\alpha}}(T-1)\\
&\leq
\sqrt{
2B\mu^2+
\frac{\alpha|\mathcal{A}|\Theta^2\mu}{4}
+2\mu\Theta
}\,T^{3/2}\\
&\quad+\sqrt{\frac{2\mu}{\alpha}}(T-1),
\end{align*}
where we used
$\sum_{t=2}^T\sqrt{t}\leq T^{3/2}$. Consequently,
\begin{align*}
\tilde{\Upsilon}_T
&\leq\frac{\theta_{T+1}}{\mu}
+2\alpha\Theta^2|\mathcal{A}|(T-1)\\
&\quad+4\Theta^2|\mathcal{A}|
\sqrt{2\alpha\mu}(T-1)\\
&\quad+4\alpha\Theta^2|\mathcal{A}|
\sqrt{
2B\mu^2+
\frac{\alpha|\mathcal{A}|\Theta^2\mu}{4}
+2\mu\Theta
}\,T^{3/2}\\
&\quad+2\Theta-v,
\end{align*}
which completes the proof.

We next present the proof of Theorem~\ref{coro-const-lag}. For each time slot $t=1,\ldots,T$, define $I_t=C_C(a^t,b^t)-v$, and the corresponding centered random variables $\tilde{I}_t=I_t-\mathbb{E}_{P^t}[I_t]=C_C(a^t,b^t)
    -\mathbb{E}_{P^t}[C_C(a,b^t)]$. Consider a fixed sequence of job requests $\{b^t\}_{t=1}^T$ and let $\mathcal{F}_t=\sigma(a^1,\ldots,a^t)$ be the filtration generated by the randomized reservation decisions. Since $P^t$ is determined by the information available before sampling $a^t$, we have
$\mathbb{E}[\tilde{I}_t
    \mid\mathcal{F}_{t-1}]=0$. Consequently, $J_T=\sum_{t=1}^T\tilde{I}_t$ is a martingale. Moreover, by Assumption~\ref{ass-1} and the nonnegativity of the cost functions, $0\leq C_C(a,b)\leq2\Theta,
\qquad a,b\in\mathcal A$. Thus, conditionally on $\mathcal F_{t-1}$, each $\tilde I_t$ takes values in an interval of length at most $2\Theta$. Applying the Hoeffding-Azuma inequality \cite{Azuma62}, we obtain, for any $0<\delta<1$,
\begin{align*}
\mathbb{P}\bigg(
J_T\leq
\sqrt{2T\Theta^2\log(\delta^{-1})}
\bigg)\geq1-\delta.
\end{align*}
Therefore, with probability at least $1-\delta$, $\sum_{t=1}^T I_t
\leq\sum_{t=1}^T\mathbb{E}_{P^t}[I_t]
+\sqrt{2T\Theta^2\log(\delta^{-1})}$. Since $\sum_{t=1}^T I_t=\Upsilon_T$, and  $\sum_{t=1}^T\mathbb{E}_{P^t}[I_t]
=\tilde{\Upsilon}_T$, Proposition~\ref{Theo-fit} yields
\begin{align*}
\mathbb{P}\bigg(
\Upsilon_T
\leq
\Omega_T(\alpha,\mu)
+\sqrt{2T\Theta^2\log(\delta^{-1})}
\bigg)\geq1-\delta.
\end{align*}
Dividing by $T$ gives \eqref{bound-ups-lag}, which completes the proof.
\carre


\subsection{Proof of Theorem $4.2$}
\label{coro-lag-reg-proof}

We first establish an upper bound on the expected regret $\tilde{R}_T^K$ defined in \eqref{stat-reg-K}, associated with the sequence $\{P^t\}_{t=1}^T$
of probability distributions generated by Algorithm~\ref{al:algorithm_1}.

  \begin{prop}
Suppose Assumptions \ref{ass-1} hold and let $\lambda_1=0$. Then, the expected regret associated with the sequence of probability distributions generated by Algorithm \ref{al:algorithm_1} satisfies, for any $1\leq K\leq T$,
\begin{equation}
\begin{split}
\tilde{R}_T^K
&\leq
\mu B\frac{(K-1)(2K-1)}{6}
+\frac{1}{\alpha}\\
&\quad+(T-K)
\left(\mu BK+\frac{\alpha|\mathcal{A}|\Theta^2}{8}\right)+\Theta K.
\label{reg-up-bound-K}
\end{split}
\end{equation}
\label{Theo-regret-K}
\end{prop} 

The proof of Proposition \ref{Theo-regret-K} is again divided into the following technical results.

\begin{lem}
For any sequence of probability distributions $\{P^t\}_{t=1}^T\subset\mathcal{P}(\mathcal{A})$ generated by Algorithm~\ref{al:algorithm_1}, and for any $t\geq 2$ and $K\geq 1$
such that $t+K-1\leq T$,
\begin{equation}
\begin{split}
&\sum_{\tau=0}^{K-1}\lambda_{t+\tau}
\bigg(
\mathbb{E}_{P^{t+\tau}}
[C_C(a,b^{t+\tau-1})]-v
\bigg)\\
&\leq
\lambda_t\sum_{\tau=0}^{K-1}
\bigg(
\mathbb{E}_{P^{t+\tau}}
[C_C(a,b^{t+\tau-1})]-v
\bigg)
+\mu BK(K-1).
\label{ineq-lamb+viol}
\end{split}
\end{equation}
\label{lamb+viol-lem}
\end{lem}

\proof
By the nonexpansiveness of the projection onto the nonnegative real line and the multiplier update \eqref{lamb-func-new}, we have, for all $t\geq 2$,
$|\lambda_{t+1}-\lambda_t|\leq
\mu\bigg|
\mathbb{E}_{P^t}
[C_C(a,b^{t-1})]-v
\bigg|\leq \mu\sqrt{2B}$, where the last inequality follows from Assumption~\ref{ass-1}, the nonnegativity of the constraint cost, and the definition of $B$ in Lemma \ref{lag-mult-bound}. Consequently, for any $\tau\geq 1$,
$|\lambda_{t+\tau}-\lambda_t|
\leq
\sum_{i=0}^{\tau-1}
|\lambda_{t+i+1}-\lambda_{t+i}|\\
\leq \mu\tau\sqrt{2B}$. Therefore,
\begin{align*}
&\sum_{\tau=0}^{K-1}
\lambda_{t+\tau}
\bigg(
\mathbb{E}_{P^{t+\tau}}
[C_C(a,b^{t+\tau-1})]-v
\bigg)\\
&\leq
\lambda_t\sum_{\tau=0}^{K-1}
\bigg(
\mathbb{E}_{P^{t+\tau}}
[C_C(a,b^{t+\tau-1})]-v
\bigg)\\
&\quad+
2\mu B\sum_{\tau=0}^{K-1}\tau\\
&=
\lambda_t\sum_{\tau=0}^{K-1}
\bigg(
\mathbb{E}_{P^{t+\tau}}
[C_C(a,b^{t+\tau-1})]-v
\bigg)
+\mu BK(K-1),
\end{align*}
which completes the proof.
\carre

We now proceed with the proof of Proposition~\ref{Theo-regret-K}. First, suppose that $1\leq K<T$. Applying Lemma~\ref{Delta-bound} with $P=P_K^\star$, we obtain, for all $t\geq 2$,
\begin{align*}
\frac{\Delta(\lambda_t)}{\mu}
&\leq B\mu
+\frac{\alpha|\mathcal{A}|\Theta^2}{8}
+\mathbb{E}_{P_K^\star}[C_R(a)]
-\mathbb{E}_{P^{t-1}}[C_R(a)]\\
&\quad+\lambda_t
\big(
\mathbb{E}_{P_K^\star}[C_C(a,b^{t-1})]-v
\big)\\
&\quad+\frac{1}{2\alpha}
\big(
\|P_K^\star-P^{t-1}\|^2
-\|P_K^\star-P^t\|^2
\big).
\end{align*}
Summing this inequality over $t,\ldots,t+K-1$, and applying Lemma~\ref{lamb+viol-lem}, gives
\begin{align*}
&\sum_{\tau=0}^{K-1}
\frac{\Delta(\lambda_{t+\tau})}{\mu}\\
&\leq K B\mu
+\frac{\alpha|\mathcal{A}|\Theta^2 K}{8}
+\mu BK(K-1)\\
&\quad+\sum_{\tau=0}^{K-1}
\big(
\mathbb{E}_{P_K^\star}[C_R(a)]
-\mathbb{E}_{P^{t+\tau-1}}[C_R(a)]
\big)\\
&\quad+\frac{1}{2\alpha}
\sum_{\tau=0}^{K-1}
\big(
\|P_K^\star-P^{t+\tau-1}\|^2
-\|P_K^\star-P^{t+\tau}\|^2
\big),
\end{align*}
where we used the feasibility condition 
\begin{align*}
   \sum_{\tau=0}^{K-1}
\big(
\mathbb{E}_{P_K^\star}
[C_C(a,b^{t+\tau-1})]-v
\big)
\leq 0. 
\end{align*}
Summing over $t=2,\ldots,T-K+1$ and rearranging, we obtain
\begin{align*}
&\sum_{t=2}^{T-K+1}
\sum_{\tau=0}^{K-1}
\big(
\mathbb{E}_{P^{t+\tau-1}}[C_R(a)]
-\mathbb{E}_{P_K^\star}[C_R(a)]
\big)\\
&\leq K(T-K)
\left(
B\mu+\frac{\alpha|\mathcal{A}|\Theta^2}{8}
+\mu B(K-1)
\right)\\
&\quad+\frac{1}{2\alpha}
\sum_{\tau=0}^{K-1}
\sum_{t=2}^{T-K+1}
\big(
\|P_K^\star-P^{t+\tau-1}\|^2
-\|P_K^\star-P^{t+\tau}\|^2
\big)\\
&\quad-
\sum_{\tau=0}^{K-1}
\sum_{t=2}^{T-K+1}
\frac{\Delta(\lambda_{t+\tau})}{\mu}.
\end{align*}
By telescoping and using the fact that the squared Euclidean distance between
two probability distributions is at most $2$, we have
\begin{align*}
&\frac{1}{2\alpha}
\sum_{\tau=0}^{K-1}
\sum_{t=2}^{T-K+1}
\big(
\|P_K^\star-P^{t+\tau-1}\|^2
-\|P_K^\star-P^{t+\tau}\|^2
\big)
\leq\frac K\alpha.
\end{align*}
Moreover, recalling that
$\Delta(\lambda_t)
=(\lambda_{t+1}^2-\lambda_t^2)/2$,
we obtain
\begin{align*}
\sum_{\tau=0}^{K-1}
\sum_{t=2}^{T-K+1}
\frac{\Delta(\lambda_{t+\tau})}{\mu}
&=\frac{1}{2\mu}
\sum_{\tau=0}^{K-1}
\big(
\lambda_{T-K+\tau+2}^2
-\lambda_{\tau+2}^2
\big)\\
&\geq-\frac{1}{2\mu}
\sum_{\tau=0}^{K-1}
\lambda_{\tau+2}^2.
\end{align*}
Since $\lambda_2=0$ and, by the nonexpansiveness of the dual projection,
$|\lambda_{t+1}-\lambda_t|
\leq\mu\sqrt{2B}$, we have $\lambda_{\tau+2}\leq\tau\mu\sqrt{2B}$. Consequently,
\begin{align*}
\sum_{\tau=0}^{K-1}
\sum_{t=2}^{T-K+1}
\frac{\Delta(\lambda_{t+\tau})}{\mu}
&\geq-\mu B\sum_{\tau=0}^{K-1}\tau^2\\
&=-\mu B\frac{K(K-1)(2K-1)}6.
\end{align*}
Combining these inequalities yields
\begin{align}
&\sum_{t=2}^{T-K+1}
\sum_{\tau=0}^{K-1}
\big(
\mathbb{E}_{P^{t+\tau-1}}[C_R(a)]
-\mathbb{E}_{P_K^\star}[C_R(a)]
\big)\nonumber\\
&\leq K(T-K)
\left(
\mu BK+\frac{\alpha|\mathcal{A}|\Theta^2}{8}
\right)
+\frac K\alpha\nonumber\\
&\quad+\mu B\frac{K(K-1)(2K-1)}6.
\label{ineq63}
\end{align}
To obtain the expected regret over the entire horizon, observe that the double sum on the left-hand side counts $K(T-K)$ reservation-cost differences,
whereas the full sum multiplied by $K$ contains $KT$ terms. Since $0\leq C_R(a)\leq\Theta$, each reservation-cost difference is bounded above by $\Theta$. The missing contributions can therefore be bounded by $\Theta K^2$, giving
\begin{align*}
K\tilde R_T^K
&\leq
\sum_{t=2}^{T-K+1}
\sum_{\tau=0}^{K-1}
\big(
\mathbb{E}_{P^{t+\tau-1}}[C_R(a)]
-\mathbb{E}_{P_K^\star}[C_R(a)]
\big)
+\Theta K^2.
\end{align*}
Using \eqref{ineq63} and dividing by $K$, we conclude that
\begin{align*}
\tilde R_T^K
&\leq
\mu B\frac{(K-1)(2K-1)}6
+\frac1\alpha\\
&\quad+(T-K)
\left(
\mu BK+\frac{\alpha|\mathcal{A}|\Theta^2}{8}
\right)
+\Theta K.
\end{align*}
Finally, when $K=T$, the same bound holds trivially since
$\tilde R_T^T\leq\Theta T$. This completes the proof.
\carre

We now present the proof of Theorem~\ref{coro-reg-lag}. Define the random variables $X^t=C_R(a^t)-\mathbb{E}_{P^t}[C_R(a)]$. Consider a fixed sequence of job requests and let $\mathcal{F}_t=\sigma(a^1,\ldots,a^t)$ be the filtration generated by the randomized reservation decisions. Since $P^t$ is determined by the information available before sampling $a^t$, we have
$\mathbb{E}[X^t\mid\mathcal{F}_{t-1}]=0$. Moreover, by Assumption~\ref{ass-1} and the nonnegativity of the reservation costs, $|X^t|\leq\Theta$. Consequently, $\{X^t\}_{t=1}^T$ is a sequence of bounded martingale differences, and $Y_T=\sum_{t=1}^T X^t$ is a martingale. Applying the Hoeffding--Azuma inequality \cite{boucheron2003}, we obtain, for any
$0<\delta<1$, $\mathbb{P}\bigg(
Y_T\leq
\sqrt{2T\Theta^2\log(\delta^{-1})}
\bigg)\geq1-\delta$. Therefore, with probability at least
$1-\delta$, $\sum_{t=1}^T C_R(a^t)\leq
\sum_{t=1}^T\mathbb{E}_{P^t}[C_R(a)]\quad+
\sqrt{2T\Theta^2\log(\delta^{-1})}$. Furthermore, since the Dirac distribution $\delta_{a_K^\star}$ associated with the deterministic $K$-benchmark is feasible for problem~\eqref{p-star-stat-K}, the optimality of $P_K^\star$ yields
$\mathbb{E}_{P_K^\star}[C_R(a)]\leq
\mathbb{E}_{\delta_{a_K^\star}}[C_R(a)]=C_R(a_K^\star)$. Consequently, with probability at least $1-\delta$, the realized regret satisfies
\begin{align*}
R_T^K
&=\sum_{t=1}^T
\big(C_R(a^t)-C_R(a_K^\star)\big)\\
&\leq
\sum_{t=1}^T
\big(C_R(a^t)
-\mathbb{E}_{P_K^\star}[C_R(a)]\big)\\
&=\tilde R_T^K+Y_T\\
&\leq
\tilde R_T^K+
\sqrt{2T\Theta^2\log(\delta^{-1})}.
\end{align*}
Finally, applying Proposition~\ref{Theo-regret-K} and dividing by $T$ gives
\eqref{reg-non-rand-bound}, which completes the proof.
\carre

\section{Training and Construction of the TS-FIS Cost Models}
\label{app:ml_method}

This appendix describes the offline construction of the reservation-cost consequent vector $\theta_R$ and the constraint-cost consequent matrix $\Theta_C$ used in Section~\ref{sec:fuzzy_lagrange}.

\subsection{Cost Models and Training Data}
\label{app:cost_tables}
\label{app:CR_fis}
\label{app:CR_data}
\label{app:CC_reduction}

The training data are obtained from the cost functions defined in Section~\ref{sec:model-sec}. We collect the reservation costs in
$\mathbf C_R=[C_R(a)]_{a\in\mathcal A}\in\mathbb R^{|\mathcal A|}$
and the constraint costs in $\mathbf C_C=[C_C(a,b)]_{a,b\in\mathcal A}
\in\mathbb R^{|\mathcal A|\times|\mathcal A|}$. Each entry of $\mathbf C_C$ is computed by solving the transfer optimization problem~\eqref{delta-opt-prob}.

Using the normalized rule-activation vector $\Phi(a)$ defined in Appendix~\ref{ssec:ts_fis}, the cost models are expressed as
\begin{equation}
\widehat C_R(a)=\Phi(a)^\top\theta_R,
\qquad
\widehat C_C(a,b)=\Phi(a)^\top\Theta_C\Phi(b),
\label{eq:CR_fis_app}
\end{equation}
where $\theta_R\in\mathbb R^{L_R}$ and $\Theta_C\in\mathbb R^{L_R\times L_R}$,
with $L_R=M^N$. The request-conditioned representation is obtained by setting
\begin{equation}
\theta_C(b)=\Theta_C\Phi(b).
\label{eq:thetaC_b}
\end{equation}
Since at most $2^N$ request-side rules are active, this vector can be computed using at most $2^N$ columns of $\Theta_C$.

\subsection{Least-Squares Training}
\label{app:ls_training}

Let $\Phi_R=[\Phi(a)]_{a\in\mathcal A}\in\mathbb R^{L_R\times|\mathcal A|}$
and define the Gram matrix $G=\Phi_R\Phi_R^\top$. The consequent parameters are obtained by solving
\begin{equation}
\begin{aligned}
\min_{\theta\in\mathbb R^{L_R}}\quad&
\|\mathbf C_R-\Phi_R^\top\theta\|_2^2,\\
\min_{\Theta\in\mathbb R^{L_R\times L_R}}\quad&
\|\mathbf C_C-\Phi_R^\top\Theta\Phi_R\|_F^2.
\end{aligned}
\end{equation}
Assuming that $\Phi_R$ has full row rank, the least-squares solutions are
\begin{equation}
\theta_R=G^{-1}\Phi_R\mathbf C_R,
\qquad
\Theta_C=
G^{-1}\Phi_R\mathbf C_C\Phi_R^\top G^{-1}.
\label{eq:ls_closed_form}
\end{equation}
In practice, the corresponding linear systems can be solved without explicitly inverting $G$; a pseudoinverse or regularization may be used if $G$ is singular.

The resulting coefficients approximate pointwise costs and do not necessarily equal the expected costs under the reservation policy induced by FOLM. Thus, the
rule-space costs in Section~\ref{sec:fuzzy_lagrange} are interpreted as surrogates. The separable least-squares formulation requires only systems
involving the $L_R\times L_R$ matrix $G$, rather than a generic system of dimension $L_R^2$.

For the three-server experiments, $L_R=343$, so the trained models contain
$L_R+L_R^2=117{,}992$ parameters, compared with $|\mathcal A|^2=1{,}771{,}561$ entries in the original constraint-cost table. This reduces online storage requirements, although constructing the full training tables remains an offline cost.

\section{Transform-Expand-Sample (TES) Algorithm}
\label{app:tes}

We generate temporally correlated requests using the Transform-Expand-Sample (TES) method~\cite{melamed1993}. For each server, initialize $u^1\sim\operatorname{Unif}[0,1)$ and construct the sequence
$u^{t+1}=\langle u^t+v^t\rangle,
v^t\sim\operatorname{Unif}[-\xi,\xi]$, where $\langle x\rangle=x-\lfloor x\rfloor$ and the innovations are independent. The stitching transformation
$U^t=2\min\{u^t,1-u^t\}$ preserves the uniform marginal distribution on $[0,1]$.
The requests are then generated using $b^t=\min\{F_{\lambda}^{-1}(U^t),m\}$,
where $F_{\lambda}^{-1}$ denotes the quantile function of the Poisson distribution with mean $\lambda$, and $m$ is the maximum admissible request level. Independent TES streams are generated for the three servers with Poisson means $(2,3,1)$ and $m=10$. The parameter $\xi\in(0,0.5]$ controls temporal
dependence: $\xi=0.5$ yields independent requests, whereas smaller values introduce temporal correlation.

\section*{Acknowledgment}

During the preparation of this manuscript, the authors used generative AI tools
(Claude, Anthropic, and ChatGPT, OpenAI) to assist with language editing,
the presentation and interpretation of numerical results in Section~\ref{sec:results}, the development of MATLAB scripts
for Figs.~\ref{fig:perf_cor}-\ref{fig:perf_adv} and~\ref{fig:bounds},
and the verification of intermediate calculations in the theoretical analysis
and Appendix~\ref{sec:proofs}. All mathematical arguments, numerical results, and AI-assisted material were independently reviewed and validated by the authors, who take full responsibility for the content of this article.

\bibliography{references}
\bibliographystyle{IEEEtran}


\begin{IEEEbiographynophoto}{Ahmed Sid-Ali}
received the Ph.D. degree in mathematics from Universit\'e Laval, Qu\'ebec,
QC, Canada, in 2018. From 2019 to 2022, he was a Postdoctoral Fellow with the School of Mathematics and Statistics, Carleton University,
Ottawa, ON, Canada. He subsequently joined Carleton University as a Research
Associate. In 2026, he was a Research Assistant Professor with the Department
of Mathematics and Statistics, Concordia University, Montr\'eal, QC,
Canada. His research interests include applied probability, stochastic
processes, interacting particle systems, statistical inference, online
optimization, and applications to queueing and communication networks.
\end{IEEEbiographynophoto}

\begin{IEEEbiographynophoto}{Amirhossein Asgharnia}
received the B.Sc. and M.Sc. degrees in mechanical engineering from the
University of Guilan, Rasht, Iran, in 2015 and 2018, respectively,
and the Ph.D. degree in electrical and computer engineering from
Carleton University, Ottawa, ON, Canada, in 2023. He has conducted postdoctoral research at Carleton University. His research interests include reinforcement learning, fuzzy inference systems, multiagent systems, online optimization, robotics, and machine learning.
\end{IEEEbiographynophoto}

\begin{IEEEbiographynophoto}{Ioannis Lambadaris}
received the M.Sc. degree in engineering from Brown University, Providence, RI,
USA, in 1985, and the Ph.D. degree in electrical engineering from the
University of Maryland, College Park, MD, USA, in 1991. He is a Chancellor's Professor with the Department of Systems and Computer Engineering, Carleton University, Ottawa, ON, Canada, where he holds the Ericsson Chair in 5G Wireless
Research. His research interests include stochastic modeling and
control, performance analysis and optimization of communication
networks, and wireless networking.
\end{IEEEbiographynophoto}

\begin{IEEEbiographynophoto}{Yiqiang Q. Zhao} received the Ph.D. degree in mathematics and statistics from the University of Saskatchewan, Saskatoon, SK, Canada, in 1990. He is a Professor with the School of Mathematics and Statistics, Carleton University, Ottawa, ON, Canada. He previously served as Associate Dean of the Faculty of Science and Director of the School of Mathematics and Statistics. His research interests include applied probability, stochastic processes, queueing theory, stochastic modeling, and the performance analysis and optimization of communication networks.
\end{IEEEbiographynophoto}

\begin{IEEEbiographynophoto}{Gennady Shaikhet}
received the M.Sc. and Ph.D. degrees in statistics from the Technion-Israel
Institute of Technology, Haifa, Israel, in 2003 and 2007, respectively. He held a postdoctoral research position at Carnegie Mellon University, Pittsburgh, PA, USA. He is an Associate Professor with the School of Mathematics and Statistics, Carleton University, Ottawa, ON, Canada. His research
interests include probability theory, stochastic processes, stochastic
control, queueing networks, and large-scale service systems.
\end{IEEEbiographynophoto}

\end{document}